\documentclass{article}

\PassOptionsToPackage{numbers, compress}{natbib}

\usepackage[main, final]{neurips_2026}

\usepackage[utf8]{inputenc} 
\usepackage[T1]{fontenc}    
\usepackage{hyperref}       
\usepackage{url}            
\usepackage{booktabs}       
\usepackage{amsfonts}       
\usepackage{nicefrac}       
\usepackage{microtype}      
\usepackage[table]{xcolor}
\usepackage{amsmath}
\usepackage[capitalize]{cleveref}
\usepackage{graphicx}
\usepackage{caption}
\usepackage{multirow}
\usepackage{placeins}

\crefname{subsection}{Sec.}{Secs.}
\Crefname{subsection}{Sec.}{Secs.}
\crefname{subsubsection}{Sec.}{Secs.}
\Crefname{subsubsection}{Sec.}{Secs.}

\title{3D Consistency Tokens: Explicit Geometric Anchors for Feedforward 3D Gaussian Splatting}

\author{%
  Seungtae Nam$^{1}$\thanks{Equal contribution.} \qquad
  Jungwoo Kim$^{1}$\footnotemark[1] \qquad
  Gyeongjin Kang$^{1}$ \qquad
  Younggeun Lee$^{2}$ \\[2pt]
  \textbf{Seungkwon Yang}$^{1}$ \qquad
  \textbf{Eunbyung Park}$^{1}$\thanks{Corresponding author.} \\[4pt]
  $^{1}$Yonsei University \qquad
  $^{2}$Sungkyunkwan University
}

\begin{document}

\maketitle

\vspace{-11mm}

\begin{figure}[h]
    \centering
    \includegraphics[width=1.0\textwidth]{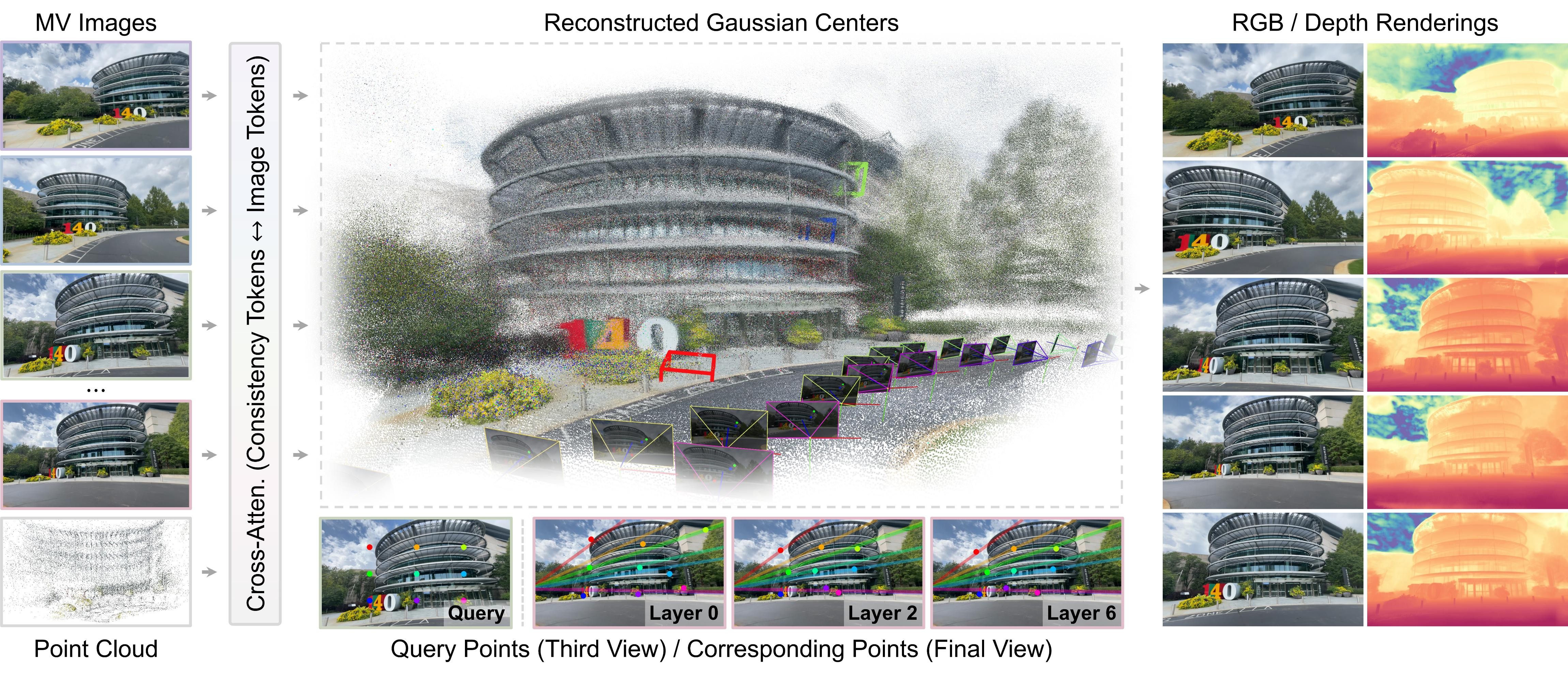}
    
    \vspace{-3mm}
    
    \caption{
        Overview of the proposed pipeline. Given multi-view images and a scene point cloud obtained from either COLMAP or a geometry foundation model, our model reconstructs a Gaussian scene in a single forward pass. The point cloud is encoded into 3D consistency tokens, which serve as anchors that route each image token to its matches in other views, promoting cross-view consistency.
    }
    \label{fig:main_teaser}
\end{figure}

\vspace{-2mm}

\begin{abstract}
Feedforward generalizable Gaussian models offer an efficient alternative to optimization-based methods but still lag in rendering quality. One potential factor is their use of geometry. Unlike optimization-based methods, which typically use explicit scene point clouds, feedforward models primarily rely on image features to infer scene geometry. In this work, we present \textit{3D consistency tokens}, a compact set of 3D anchors that provide a shared reference for establishing cross-view correspondences. Through bidirectional cross-attention, image tokens observing the same 3D region interact with the consistency token anchored to that region, thereby establishing implicit cross-view correspondences. Since the Gaussians are still predicted from the image tokens, their spatial coverage is not constrained by the density or completeness of the input point cloud. This allows a single architecture to leverage point clouds from diverse sources, from sparse COLMAP reconstructions to dense predictions from geometry foundation models. On DL3DV, our method achieves the best performance among feedforward baselines with both types of point clouds. With COLMAP point clouds, it also achieves quality competitive with optimization-based methods, including in zero-shot evaluations on Mip-NeRF 360 and Tanks \& Temples. Furthermore, a variant without multi-view attention still produces view-consistent reconstructions even from sparse and incomplete point clouds, which demonstrates that the consistency tokens can establish implicit correspondences between image tokens observing the same 3D regions.
\end{abstract}

\section{Introduction}
\label{sec:introduction}

Feedforward generalizable Gaussian models~\cite{charatan2024pixelsplat, chen2024mvsplat, kang2025selfsplat, ye2024noposplat, ye2025yonosplat, sun2025uni3r} have recently emerged as an efficient alternative to conventional optimization-based Gaussian scene reconstruction pipelines~\cite{kerbl20233dgs, lu2024scaffold, yu2024mip, fang2024mini, mallick2024taming, dhiman2024turbo}. By leveraging large-scale priors learned from diverse multi-view datasets~\cite{zhou2018re10k, ling2024dl3dv, deitke2023objaverse}, these methods generalize across scenes and amortize per-scene optimization into a single forward pass, yielding substantial gains in reconstruction speed. Transformer-based architectures, in particular, have demonstrated strong performance through dense multi-view attention, in which each image token attends to every token across all views and thereby implicitly establishes cross-view correspondences~\cite{zhang2024gslrm}. Such correspondences allow the model to align the predicted Gaussian primitives within a common coordinate frame, promoting rendering consistency across viewpoints.

Despite this progress, the rendering quality of feedforward models still lags behind that of optimization-based methods. One potential factor behind this gap lies in how the two approaches obtain scene geometry. Optimization-based methods typically initialize the Gaussians from a scene point cloud and iteratively reposition the Gaussians so that they project onto matching pixels. Feedforward models, in contrast, receive no explicit geometry and must recover it through the correspondences they establish from images alone. This contrast motivates us to explore how explicit geometry can be incorporated into feedforward Gaussian models to narrow the gap in rendering quality. 

A natural approach is to place Gaussians directly at the input points and train a network to predict their remaining attributes. This design, however, ties the reconstruction to the quality of the input point cloud, which varies considerably with its source. COLMAP~\cite{schoenberger2016sfm} point clouds are geometrically precise but sparse by design, as points are triangulated only where features can be reliably matched across views. Geometry foundation models~\cite{wang2025vggt, wang2025pi3, lin2025depthanything3}, on the other hand, provide dense coverage, but their per-view predictions may not align perfectly across views. Anchoring Gaussians to these points would therefore require source-specific mechanisms to densify sparse inputs or reconcile inconsistent ones, and completing missing geometry in a single forward pass is itself non-trivial.

In this work, we present \textit{3D consistency tokens}, a compact set of anchors that ground cross-view correspondence in the scene point cloud. Our key insight is that a point cloud, even when sparse or incomplete, can serve as a shared reference for relating different views. Image tokens from different views observing the same 3D region attend to the anchor representing that region, which implicitly places them in correspondence. The Gaussians themselves are still predicted from image tokens, and therefore cover every observed region regardless of how densely or completely the point cloud samples the scene. This allows a single architecture to accommodate point clouds from different sources as geometry priors, while retaining the single-pass efficiency of feedforward models.

We realize this idea with an architecture that alternates between processing each token set and exchanging information across them. The core block applies global self-attention among the consistency tokens and view-wise self-attention within each view, followed by bidirectional cross-attention between the two token sets. Through cross-attention to the consistency tokens, image tokens from different views that observe the same 3D region are routed to common anchors and placed in correspondence. In the opposite direction, the consistency tokens attend to the image tokens to absorb appearance cues, so that the two modalities co-adapt as they evolve through the network. 

We evaluate our approach with point clouds from both COLMAP and Depth Anything 3 (DA3), and it improves over prior feedforward models in both cases. With COLMAP point clouds, it achieves the best results among feedforward methods on the DL3DV benchmark~\cite{ling2024dl3dv}, performs comparably or better in zero-shot evaluations on Mip-NeRF 360~\cite{barron2022mipnerf360} and Tanks \& Temples~\cite{Knapitsch2017tnt}, and attains quality competitive with optimization-based methods. With DA3 point clouds, it also surpasses the strongest baselines on the DL3DV benchmark. We further train a variant without any multi-view attention and find that it still produces view-consistent reconstructions. Our analysis shows that cross-view correspondences emerge progressively across layers, solely through the consistency tokens.

\section{Related work}
\label{sec:related_work}

\vspace{-2mm}

\noindent\textbf{Feedforward Gaussian models.}
Following pixelSplat~\cite{charatan2024pixelsplat} and Splatter Image~\cite{szymanowicz2024splatter}, subsequent methods incorporate geometric inductive biases into feedforward reconstructors via structured intermediate representations such as cost volumes~\cite{chen2024mvsplat, liu2024mvsgaussian, zhang2025transplat, xu2025depthsplat, wang2024freesplat, tang2024hisplat}, triplanes~\cite{zou2024triplane}, and voxel grids~\cite{chen2024lara, zhang2024geolrm, wang2025volsplat, miao2025evolsplat}. GS-LRM~\cite{zhang2024gslrm} removes such biases and shows that a plain transformer can recover cross-view correspondences from raw images, at the cost of attention that scales quadratically with the number of views and resolution. To mitigate this, recent work replaces the transformer with more efficient sequence backbones~\cite{ziwen2025longlrm, wang2026tttlrm, mamba2, zhang2025lact}, decouples the scene representation from the input images~\cite{kang2026ilrm}, or adopts hierarchical attention that progressively widens its scope across views~\cite{kang2026mvp}. In parallel, another line of work relaxes the requirement of known camera poses~\cite{kang2025selfsplat, zhang2025flare}, with some building on geometry foundation models~\cite{ye2024noposplat, ye2025yonosplat, sun2025uni3r, huang2025spfsplat, jiang2025anysplat, deng2025selfi}. Across these methods, scene geometry is inferred from the input images within the model.

\noindent\textbf{Explicit geometric priors for feedforward Gaussian models.}
Geometry foundation models~\cite{wang2024dust3r, leroy2024mast3r, wang2025vggt, wang2025pi3, keetha2025mapanything, lin2025depthanything3} predict dense point maps or depth in a single forward pass, making explicit geometry readily available alongside conventional Structure-from-Motion (SfM) pipelines~\cite{schoenberger2016sfm}. Recent feedforward models exploit such geometry in two ways. The first uses it to determine where Gaussians are placed, spawning Gaussians around points or anchors sampled from the given geometry~\cite{zhang2026anchorsplat, peng2026uniquer, zhang2026sparsesplat}. This provides a direct way to exploit the geometry, with the placement of Gaussians following the coverage of the input. The second injects the geometry into the image tokens, encoding per-view depth maps as additional tokens aligned with the image patches~\cite{liu2025worldmirror}. This integrates naturally with image-based architectures, while the geometry is represented on the 2D grid. Our approach explores a different use of the geometry. We encode the point cloud as a set of tokens in a shared 3D space and use them to place image tokens from all views in correspondence.

\noindent\textbf{Latent scene representations.}
A broad family of architectures aggregates input data into a compact set of latent tokens that are consumed for downstream prediction~\cite{jaegle2021perceiver, jaegle2021perceiverio}. In novel view synthesis and 3D reconstruction, such tokens serve as scene representations from which target views are rendered~\cite{jin2025lvsm, jiang2025rayzer}, as persistent states that accumulate observations over time~\cite{wang2025cut3r, chen2025ttt3r}, or as queries decoded directly into Gaussians~\cite{peng2026uniquer, ren2026tokengs, an2025c3g}. Our consistency tokens share this form, a compact token set that interacts with image tokens through attention, but are constructed entirely from a point cloud rather than learned. Each token is thus tied to an explicit 3D location, so that image tokens attending to the same token observe a common region of the scene. Unlike tokens decoded into Gaussians, the consistency tokens only guide correspondence and are not themselves decoded into the output. We examine the role of this geometric grounding in \cref{sec:ablations_on_model_design} by replacing them with learned latent tokens.

\section{Method}
\label{sec:method}

Our approach centers on 3D consistency tokens, a compact set of tokens that serve as 3D anchors for establishing cross-view correspondences. We first describe how these tokens are constructed from point clouds produced by either an SfM pipeline or a geometry foundation model (\cref{subsec:constructing_3d_consistency_tokens}). We then present the proxy attention block, in which image tokens and consistency tokens exchange information through bidirectional cross-attention (\cref{subsec:proxy_attention}). Finally, we describe the overall feedforward Gaussian scene reconstruction pipeline that integrates these components (\cref{subsec:architecture}).

\subsection{Constructing 3D Consistency Tokens}
\label{subsec:constructing_3d_consistency_tokens}

We construct the 3D consistency tokens from a scene point cloud, which can be obtained from either an SfM pipeline or a geometry foundation model. As an SfM source, we adopt COLMAP~\cite{schoenberger2016sfm}, which produces geometrically precise but sparse point clouds and is comparatively slow. As foundation-model sources, we adopt VGGT~\cite{wang2025vggt} and Depth Anything 3 (DA3)~\cite{lin2025depthanything3}, which predict dense per-pixel depth in a single forward pass and cover even textureless surfaces, although their per-view predictions may not align perfectly across views. The choice between the two source types depends primarily on the application. SfM is preferable when geometric accuracy is the priority, whereas a geometry foundation model is preferable in time-sensitive settings or when textureless regions dominate.

The point cloud from either source typically contains too many points to be processed directly by a transformer. Inspired by Point Transformer V3~\cite{wu2024ptv3} (PTv3), we reduce it to a tractable token set through serialization and grouping. The points are first ordered along a Hilbert space-filling curve~\cite{hilbert1935stetige}, which arranges spatially nearby points into contiguous segments, and the sorted sequence is partitioned into fixed-size groups. Each group of points is then linearly projected into a single token, similar to patch embedding in vision transformers. Unlike PTv3, which restricts attention locally within each group, we apply attention across all tokens to capture long-range geometric relationships throughout the scene. The resulting set of tokens constitutes our 3D consistency tokens.

\begin{figure*}[t]
    \centering
    \includegraphics[width=1.0\textwidth]{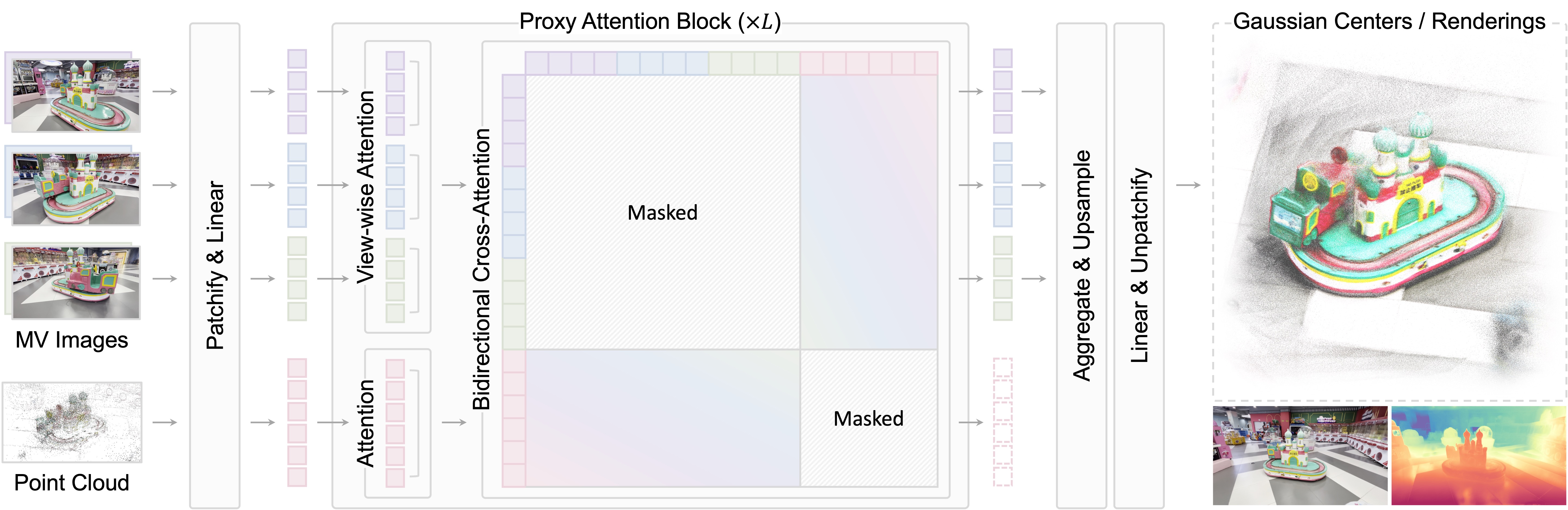}

    \vspace{-1mm}
    
    \caption{Architecture of the proposed feedforward Gaussian model. The input images and point cloud are tokenized separately and processed by a stack of proxy attention blocks, in which the image tokens and the 3D consistency tokens exchange information through bidirectional cross-attention. The image tokens are decoded into per-pixel Gaussians, while the consistency tokens are not decoded.}
    \label{fig:main_pipeline}

    \vspace{-4mm}
    
\end{figure*}

\subsection{Proxy Attention}
\label{subsec:proxy_attention}

Each proxy attention block, the core building block of our architecture, consists of four operations applied in sequence. It begins with two self-attention modules, applied independently within each token set. The consistency token branch performs global self-attention across all consistency tokens, while the image token branch applies view-wise self-attention within each input view. Depending on the configuration, this view-wise self-attention is replaced with multi-view attention across all views in selected blocks. The two token sets are then coupled through bidirectional cross-attention, in which the consistency tokens attend to the image tokens and the image tokens attend to the consistency tokens. Stacking these blocks allows the two token sets to co-adapt throughout the network.

Through this design, each image token attends to the consistency tokens whose 3D regions and features are most relevant to it, enriching its representation with global context and explicit geometry. The reciprocal direction lets each consistency token gather appearance cues from the image tokens that observe its corresponding 3D region. Over successive blocks, image tokens from different views that observe the same 3D region are routed to common consistency tokens and are thereby implicitly placed in correspondence. Cross-view correspondences are thus established through shared 3D anchors, which complements the direct token-to-token matching performed by multi-view attention.

\subsection{Architecture}
\label{subsec:architecture}

\cref{fig:main_pipeline} provides an architectural overview of the proposed feedforward Gaussian model.
The architecture comprises two linear projections that tokenize the input images and point cloud, $L$ proxy attention blocks, an
upsampling and aggregation module, and a linear Gaussian head that decodes the updated image tokens into Gaussian primitives. The consistency tokens act as routers that establish correspondences among image tokens and are not used for decoding.

\noindent\textbf{Image and consistency tokenization.}
Given a set of $M$ image patches ${x} \in \mathbb{R}^{M \times 3}$, camera origin patches $o \in \mathbb{R}^{M\times3}$, ray direction patches ${d} \in \mathbb{R}^{M \times 3}$, and ray moment patches ${o \times d} \in \mathbb{R}^{M \times 3}$, we concatenate these features along the channel axis and linearly project them to form the image tokens. For the consistency tokens, we serialize the input point cloud along a Hilbert space-filling curve~\cite{hilbert1935stetige} and partition the sorted sequence into $N$ patches $p\in\mathbb{R}^{N\times6}$, each comprising 3D coordinates and RGB colors, which we then linearly project to form the consistency tokens. These yield
\begin{align}
    {t}_{x} &= \text{Linear}_\text{image}([{x}, {o}, {d}, {o \times d}]) \in \mathbb{R}^{M \times D}, \\
    {t}_{c} &= \text{Linear}_\text{point}({p}) \in \mathbb{R}^{N \times D},
\end{align}
where $[\cdot]$ denotes concatenation along the channel axis, and $D$ is the feature dimension of each token.

\noindent\textbf{Proxy attention block.}
Each proxy attention block applies view-wise self-attention on the image tokens and global self-attention on the consistency tokens, followed by bidirectional cross-attention between the two token sets. Given intermediate image tokens ${t}_{x}^{(l-1)}$ and consistency tokens ${t}_{c}^{(l-1)}$, the $l$-th block performs
\begin{align}
    \tilde{{t}}_{x}^{(l)} &= \text{Fold}(\text{SelfAttention}(\text{Unfold}({t}_{x}^{(l-1)}))), \\
    \tilde{{t}}_{c}^{(l)} &= \text{SelfAttention}({t}_{c}^{(l-1)}), \\
    {t}_{x}^{(l)}, {t}_{c}^{(l)} &= \text{BiCrossAttention}(\tilde{{t}}_{x}^{(l)}, \tilde{{t}}_{c}^{(l)}),
\end{align}
for $l=1,\dots,L$, where $\text{Unfold}(\cdot)$ reshapes the image tokens from $\mathbb{R}^{M \times D}$ into per-view representations of shape $\mathbb{R}^{V \times (M/V) \times D}$, $V$ is the number of views, and $\text{Fold}(\cdot)$ is its inverse.

Bidirectional cross-attention exchanges information between the image and consistency tokens via two cross-attention operations, with each operation updating one set of tokens while attending to the other. Given the self-attended tokens $\tilde{{t}}_{x}^{(l)} \in \mathbb{R}^{M \times D}$ and $\tilde{{t}}_{c}^{(l)} \in \mathbb{R}^{N \times D}$, the updates are
\begin{align}
    {t}_{x}^{(l)} &= \text{softmax}\biggl(\frac{Q_{x}(\tilde{{t}}_{x}^{(l)}) \ K_{c}^\top(\tilde{{t}}_{c}^{(l)})}{\sqrt{D}}\biggr) V_{c}(\tilde{{t}}_{c}^{(l)}), \\
    {t}_{c}^{(l)} &= \text{softmax}\biggl(\frac{Q_{c}(\tilde{{t}}_{c}^{(l)}) \ K_{x}^\top(\tilde{{t}}_{x}^{(l)})}{\sqrt{D}}\biggr) V_{x}(\tilde{{t}}_{x}^{(l)}),
\end{align}
where $Q_{x}, K_{x}, V_{x}$ and $Q_{c}, K_{c}, V_{c}$ are distinct linear projections of the image and consistency tokens.

\noindent\textbf{Decoding Gaussian primitives.}
Similar to the Dense Prediction Transformer (DPT)~\cite{ranftl2021dpt}, we aggregate the image tokens from the intermediate proxy attention blocks and upsample them by a predefined scaling factor.
A lightweight linear prediction head then decodes these aggregated features into the constituent parameters of the 3D Gaussian primitives: depth, scale, rotation (represented as quaternions), spherical harmonics coefficients, and opacity.
The 3D mean of each Gaussian is analytically determined by positioning it along the camera ray at the predicted depth from the origin.

\subsection{Training Objective}
\label{subsec:training_objective}

The overall training objective comprises a reconstruction loss and an opacity regularization~\cite{imtiaz2025lvt} term:
\begin{equation}
    \mathcal{L}=\mathcal{L}_{\text{recon}} + \alpha \cdot \mathcal{L}_{\text{opacity}},
\end{equation}
where $\alpha = 0.001$.
The reconstruction loss combines a mean squared error (MSE) loss and a perceptual loss between the reconstructed images $\hat{{I}} \in \mathbb{R}^{V \times H \times W}$ and ground truth images ${I} \in \mathbb{R}^{V \times H \times W}$:
\begin{equation}
    \mathcal{L}_\text{recon}=\frac{1}{V}\sum^{V}_{i=1}||\hat{{I}}_i - {I}_i||_{2}^{2} + \lambda \cdot \text{Perceptual}(\hat{{I}}_i, {I}_i),
\end{equation}
where $\lambda=0.2$.
The opacity regularization prevents each Gaussian from exhibiting excessively high opacity in particular directions. We evaluate each Gaussian's opacity under viewing directions sampled uniformly on the unit sphere and penalize the average response.

\section{Experiments}
\label{sec:experiments}

\subsection{Experimental Setup}
\label{sec:experimental_setup}

\noindent\textbf{Architecture details.}
The model consists of 12 proxy attention blocks with a feature dimension of 768 and 12 attention heads. Similar to DA3, the first three blocks use only self-attention, applied separately within each view and to the consistency tokens. In the 4th, 7th, and 10th proxy attention blocks, view-wise self-attention is replaced with multi-view attention. The patch size is 16$\times$16 pixels for images and 8 points for point clouds, and four register tokens are appended to each token set. The Gaussian head aggregates the image tokens from the 6th, 9th, and 12th blocks.

\noindent\textbf{Training details.}
For posed experiments with COLMAP point clouds, we adopt a three-stage training strategy. We first train on the DL3DV-10K training set at 256$\times$448 resolution for 120K iterations with 32 context and 8 target views. We then finetune at 540$\times$960 for 60K iterations under the same view setting. Finally, we finetune for another 8K iterations while cycling the number of context views among 16, 32, 64, and 128. For unposed experiments, we finetune the first-stage model at 224$\times$224 for 60K iterations with COLMAP point clouds and ground-truth cameras, cycling among 6, 12, 24, and 32 context views with 6 target views. We then replace the COLMAP inputs with point clouds predicted by a frozen DA3-Giant and finetune for another 10K iterations. See \cref{tab:suppl_additional_training_details} for details.

\noindent\textbf{Evaluation settings and baselines.}
We evaluate our model in two settings that differ in point cloud source. In the unposed setting, we use DA3-predicted point clouds and cameras and compare against NoPoSplat~\cite{ye2024noposplat}, AnySplat~\cite{jiang2025anysplat}, and YoNoSplat~\cite{ye2025yonosplat} on the DL3DV benchmark at 224$\times$224. For reference, we also evaluate with COLMAP point clouds and ground-truth cameras against MVSplat~\cite{chen2024mvsplat}, DepthSplat~\cite{xu2025depthsplat}, and the posed variant of YoNoSplat. In the posed setting, we use COLMAP point clouds and compare against Long-LRM~\cite{ziwen2025longlrm}, iLRM~\cite{kang2026ilrm}, tttLRM~\cite{wang2026tttlrm}, and MVP~\cite{kang2026mvp} on the same benchmark at 540$\times$960. We also report zero-shot results on Tanks \& Temples~\cite{Knapitsch2017tnt} and Mip-NeRF 360~\cite{barron2022mipnerf360}, with 3D-GS~\cite{kerbl20233dgs} as an optimization-based reference.

\begin{table}[!t]
    \centering
    \caption{
        Unposed results on the DL3DV benchmark with varying view counts. p and k denote ground-truth poses and intrinsics, respectively. With ground-truth poses, our model uses COLMAP point clouds, and otherwise point clouds and cameras predicted by DA3. For methods without ground-truth poses, target views are aligned at evaluation time. Our model uses a patch size of 16 (196 tokens/view), whereas AnySplat and YoNoSplat use 14 (256 tokens/view).
    }

    \label{tab:main_unposed_yonosplat}
    \tiny
    \setlength{\tabcolsep}{3pt}
    \renewcommand{\arraystretch}{1.0}
    \resizebox{\textwidth}{!}{
    \begin{tabular}{
        @{}
        l cc
        @{\hskip 6pt}
        ccc ccc ccc
        @{}
    }
    \toprule

    \multirow{2}{*}{Method}
    & \multirow{2}{*}{p}
    & \multirow{2}{*}{k}
    & \multicolumn{3}{c}{6 Views}
    & \multicolumn{3}{c}{12 Views}
    & \multicolumn{3}{c}{24 Views} \\

    \cmidrule(lr){4-6}
    \cmidrule(lr){7-9}
    \cmidrule(lr){10-12}

    & &
    & PSNR$\uparrow$ & SSIM$\uparrow$ & LPIPS$\downarrow$
    & PSNR$\uparrow$ & SSIM$\uparrow$ & LPIPS$\downarrow$
    & PSNR$\uparrow$ & SSIM$\uparrow$ & LPIPS$\downarrow$ \\

    \midrule

    MVSplat & \checkmark & \checkmark
    & 22.66 & 0.760 & 0.173
    & 21.29 & 0.709 & 0.224
    & 19.98 & 0.662 & 0.269 \\

    DepthSplat & \checkmark & \checkmark
    & 23.42 & 0.797 & \textbf{0.136}
    & 21.91 & 0.753 & 0.179
    & 20.09 & 0.690 & 0.240 \\

    YoNoSplat & \checkmark & \checkmark
    & 24.72 & 0.817 & 0.139
    & 23.29 & 0.773 & 0.177
    & 22.66 & 0.758 & 0.192 \\

    Ours & \checkmark & \checkmark
    & \textbf{25.50} & \textbf{0.836} & 0.152
    & \textbf{24.89} & \textbf{0.821} & \textbf{0.167}
    & \textbf{24.68} & \textbf{0.820} & \textbf{0.169} \\

    \midrule

    NoPoSplat & & \checkmark
    & 22.77 & 0.743 & 0.179
    & 19.38 & 0.563 & 0.318
    & 17.86 & 0.495 & 0.397 \\

    YoNoSplat & & \checkmark
    & \textbf{24.89} & \textbf{0.819} & \textbf{0.138}
    & \textbf{23.15} & \textbf{0.758} & \textbf{0.183}
    & \textbf{22.35} & \textbf{0.731} & \textbf{0.205} \\

    \midrule

    AnySplat & &
    & 19.03 & 0.554 & 0.235
    & 18.94 & 0.549 & 0.262
    & 19.70 & 0.596 & 0.249 \\

    YoNoSplat & &
    & 24.53 & 0.804 & \textbf{0.142}
    & 22.93 & 0.746 & 0.187
    & 22.17 & 0.720 & 0.209 \\

    Ours & &
    & \textbf{25.52} & \textbf{0.835} & 0.150
    & \textbf{24.87} & \textbf{0.816} & \textbf{0.167}
    & \textbf{24.59} & \textbf{0.812} & \textbf{0.172} \\

    \bottomrule
    \end{tabular}
    }

    \vspace{-4mm}
    
\end{table}

\begin{table}[!t]
    \centering
    \caption{
        Posed results on the DL3DV benchmark with unseen view counts. $^\dagger$View-dependent opacity.
    }
    \label{tab:main_posed_hr}
    
    \tiny
    \setlength{\tabcolsep}{3pt}
    \renewcommand{\arraystretch}{1.0}
    
    \resizebox{\textwidth}{!}{
        \begin{tabular}{@{}l ccc ccc ccc ccc@{}}
        \toprule        
        \multirow{2}{*}{Method} & \multicolumn{3}{c}{32 Views (Trained)} & \multicolumn{3}{c}{40 Views (Unseen)} & \multicolumn{3}{c}{48 Views (Unseen)} \\
        \cmidrule(lr){2-4}\cmidrule(lr){5-7}\cmidrule(lr){8-10}
        & PSNR$\uparrow$ & SSIM$\uparrow$ & LPIPS$\downarrow$ & PSNR$\uparrow$ & SSIM$\uparrow$ & LPIPS$\downarrow$ & PSNR$\uparrow$ & SSIM$\uparrow$ & LPIPS$\downarrow$ \\
        \midrule

        3D-GS              & 24.43 & 0.827 & 0.191 & 24.92 & 0.821 & 0.190 & 26.09 & 0.849 & 0.170 \\
        \midrule
        Long-LRM           & 23.97 & 0.778 & 0.267 & 24.18 & 0.787 & 0.260 & 24.30 & 0.797 & 0.252 \\
        iLRM               & 24.30 & 0.803 & 0.256 & 24.54 & 0.811 & 0.248 & 24.78 & 0.820 & 0.240 \\
        tttLRM             & 25.06 & 0.818 & 0.216 & 25.36 & 0.826 & 0.209 & 25.82 & 0.838 & 0.198 \\
        MVP$^\dagger$      & 25.88 & 0.845 & 0.188 & 26.36 & 0.855 & 0.178 & 27.06 & 0.870 & 0.164 \\
        Ours$^\dagger$     & \textbf{26.60} & \textbf{0.861} & \textbf{0.178} & \textbf{27.10} & \textbf{0.871} & \textbf{0.169} & \textbf{27.84} & \textbf{0.886} & \textbf{0.154} \\

        \bottomrule
        \end{tabular}
    }

    \vspace{-5.5mm}
    
\end{table}

\subsection{Results}
\label{subsec:results}

\noindent\textbf{Unposed reconstruction.}
We first evaluate the unposed setting on the DL3DV benchmark with 6, 12, and 24 context views (\cref{tab:main_unposed_yonosplat}). Without ground-truth poses or intrinsics, our model achieves the best PSNR and SSIM at every view count and the best LPIPS at 12 and 24 views. Its PSNR margin over YoNoSplat, the strongest baseline, widens as more views are provided, reaching 2.42 dB at 24 views. Notably, our model performs comparably whether it takes COLMAP point clouds with ground-truth cameras or the predictions of DA3, indicating that the two sources can be used interchangeably.

\begin{figure*}[!t]
    \centering
    \includegraphics[width=1.0\textwidth]{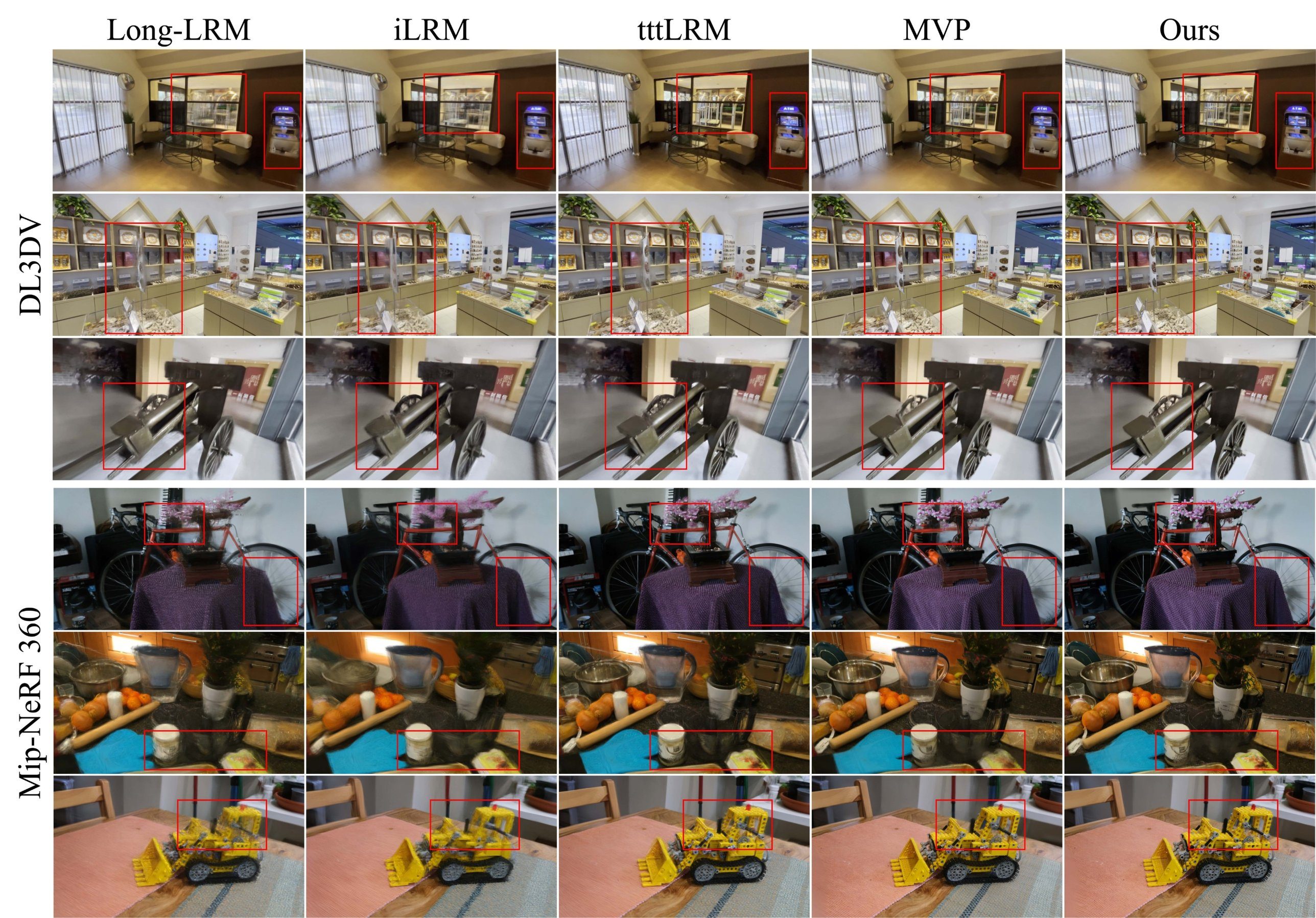}

    \vspace{-1.5mm}
    
    \caption{
        Qualitative comparisons in the posed setting with 32 input views.
    } 
    \label{fig:main_color_rendering}

    \vspace{-5mm}
    
\end{figure*}

\noindent\textbf{Posed reconstruction at high resolution.} 
We next evaluate on the DL3DV benchmark at 540$\times$960 using the second-stage checkpoint (\cref{tab:main_posed_hr}). Among feedforward methods, our model achieves the best scores on all three metrics, both with the 32 views used in training and with the unseen 40 and 48 views. It improves PSNR over MVP, the strongest baseline, by 0.72 dB at 32 views and outperforms 3D-GS at all three view counts. \cref{fig:main_color_rendering} provides qualitative comparisons with the baselines.

\noindent\textbf{Posed reconstruction across varying numbers of input views.}
We further vary the number of input views from 16 to 128 (\cref{tab:main_posed_mixed}). For this experiment, we use the third-stage checkpoint, which is finetuned with various view counts as is MVP, while the other baselines use their 32-view checkpoints. Our model achieves the best scores among feedforward methods at every view count and also exceeds 3D-GS in PSNR throughout. Its performance improves steadily as more views are provided.

\begin{figure*}[t]
    \centering
    \includegraphics[width=1.0\textwidth]{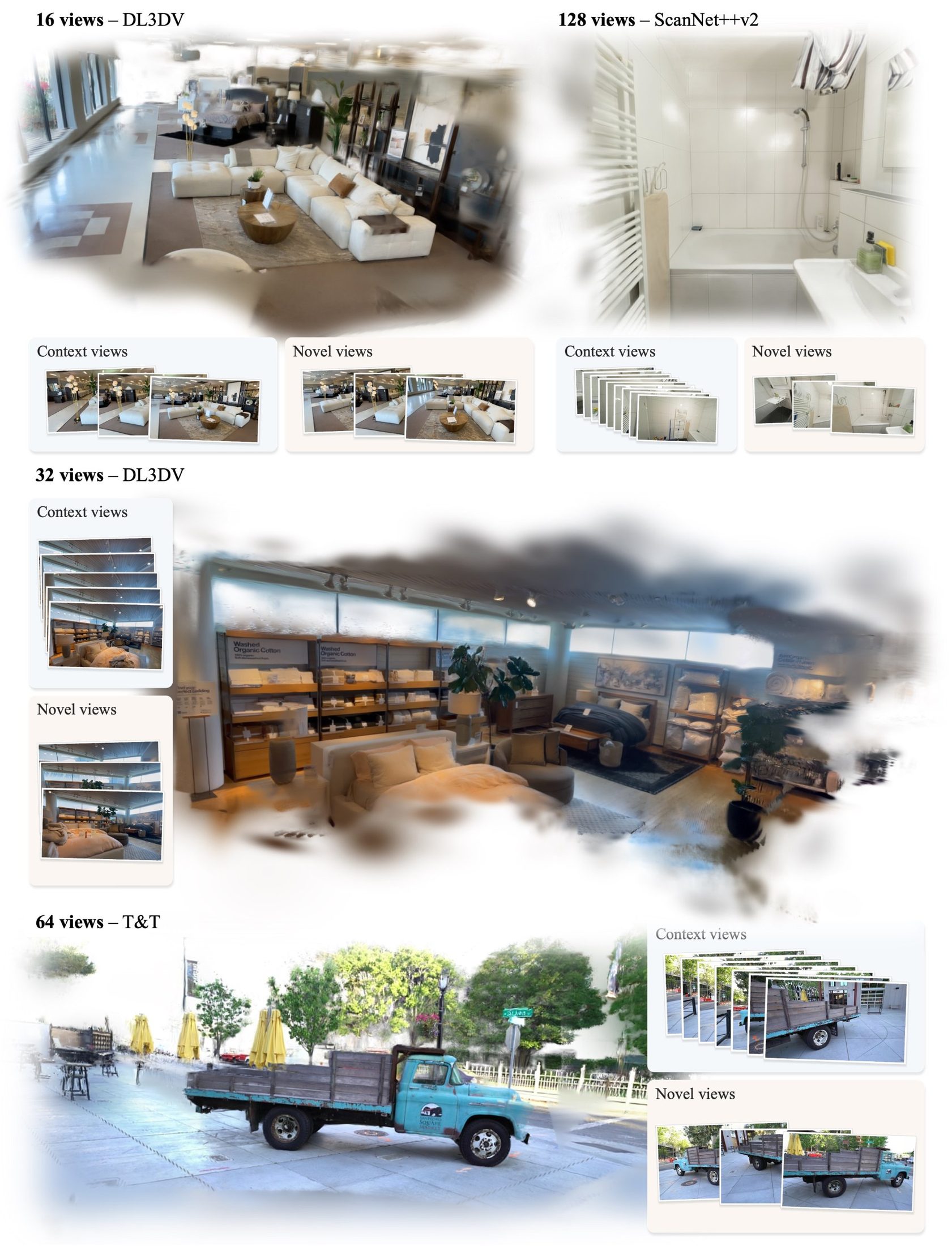}
    \caption{
        Novel-view renderings and reconstructed 3D Gaussians produced by our third-stage posed model on DL3DV~\cite{ling2024dl3dv}, Tanks \& Temples~\cite{Knapitsch2017tnt}, and ScanNet++ v2~\cite{yeshwanth2023scannet++} at 540$\times$960, with 16, 32, 64, and 128 input views. Tanks \& Temples and ScanNet++ v2 are not seen during training.
    }
    \label{fig:main_gaussian_visualization}
\end{figure*}

\noindent\textbf{Posed reconstruction on unseen datasets.}
Finally, we evaluate zero-shot transfer to Tanks \& Temples and Mip-NeRF 360 (\cref{tab:main_posed_mixed_zeroshot}), neither of which is seen during training. Our model performs on par with MVP on Tanks \& Temples and achieves the best scores on Mip-NeRF 360 across all metrics and view counts. It outperforms 3D-GS on Tanks \& Temples at all view counts and Mip-NeRF 360 at 32 views, while 3D-GS benefits more from denser observations at higher view counts. \cref{fig:main_gaussian_visualization} further visualizes our renderings and the reconstructed 3D Gaussians across datasets and view counts.

\begin{table}[!t]
    \centering
    \caption{
        Posed results on the DL3DV benchmark with varying view counts. $^\dagger$View-dependent opacity.
    }
    
    \label{tab:main_posed_mixed}
    \scriptsize
    \setlength{\tabcolsep}{2pt}
    \renewcommand{\arraystretch}{1.0}

    \resizebox{\textwidth}{!}{
        \begin{tabular}{@{}l ccc ccc ccc ccc@{}}
        \toprule
        \multirow{2}{*}{Method} & \multicolumn{3}{c}{16 Views} & \multicolumn{3}{c}{32 Views} & \multicolumn{3}{c}{64 Views} & \multicolumn{3}{c}{128 Views} \\
        \cmidrule(lr){2-4}\cmidrule(lr){5-7}\cmidrule(lr){8-10}\cmidrule(lr){11-13}
        & PSNR$\uparrow$ & SSIM${\uparrow}$ & LPIPS${\downarrow}$ & PSNR$\uparrow$ & SSIM${\uparrow}$ & LPIPS${\downarrow}$ & PSNR$\uparrow$ & SSIM${\uparrow}$ & LPIPS${\downarrow}$ & PSNR$\uparrow$ & SSIM${\uparrow}$ & LPIPS${\downarrow}$ \\ 
        \midrule

        3D-GS              & 21.48 & 0.753 & 0.252 & 24.43 & 0.827 & 0.191 & 27.34 & 0.883 & 0.146 & 29.43 & 0.914 & 0.123 \\
        \midrule
        Long-LRM           & 21.05 & 0.708 & 0.297 & 23.97 & 0.778 & 0.267 & 23.60 & 0.789 & 0.260 & 21.24 & 0.739 & 0.308 \\
        iLRM               & 21.92 & 0.748 & 0.316 & 24.30 & 0.803 & 0.256 & 24.44 & 0.819 & 0.240 & 22.98 & 0.807 & 0.249 \\
        tttLRM             & 23.61 & 0.777 & 0.253 & 25.06 & 0.818 & 0.216 & 25.95 & 0.842 & 0.196 & 25.42 & 0.848 & 0.193 \\
        MVP$^\dagger$      & 23.78 & 0.798 & 0.239 & 25.96 & 0.847 & 0.187 & 27.73 & 0.881 & 0.154 & 29.02 & 0.903 & 0.134 \\
        Ours$^\dagger$     & \textbf{24.36} & \textbf{0.814} & \textbf{0.230} & \textbf{26.58} & \textbf{0.860} & \textbf{0.179} & \textbf{28.38} & \textbf{0.892} & \textbf{0.147} & \textbf{29.71} & \textbf{0.912} & \textbf{0.127} \\

        \bottomrule
        \end{tabular}
    }

    \vspace{-5mm}
    
\end{table}

\begin{table}[!t]
    \centering
    \caption{
        Zero-shot posed results on Tanks \& Temples and Mip-NeRF 360. $^\dagger$View-dependent opacity.
    }
    
    \label{tab:main_posed_mixed_zeroshot}
    \scriptsize
    \setlength{\tabcolsep}{1pt}
    \renewcommand{\arraystretch}{1.1}

    \resizebox{\textwidth}{!}{
    \begin{tabular}{
        @{}
        l
        ccc ccc ccc
        @{\hskip 8pt}
        ccc ccc ccc
        @{}
    }
    \toprule

    \multirow{3}{*}{Method}
    & \multicolumn{9}{c}{Tanks \& Temples}
    & \multicolumn{9}{c}{Mip-NeRF 360} \\

    \cmidrule(lr){2-10}
    \cmidrule(lr){11-19}

    & \multicolumn{3}{c}{32 Views}
    & \multicolumn{3}{c}{64 Views}
    & \multicolumn{3}{c}{128 Views}
    & \multicolumn{3}{c}{32 Views}
    & \multicolumn{3}{c}{64 Views}
    & \multicolumn{3}{c}{128 Views} \\

    \cmidrule(lr){2-4}
    \cmidrule(lr){5-7}
    \cmidrule(lr){8-10}
    \cmidrule(lr){11-13}
    \cmidrule(lr){14-16}
    \cmidrule(lr){17-19}

    & PSNR$\uparrow$ & SSIM$\uparrow$ & LPIPS$\downarrow$
    & PSNR$\uparrow$ & SSIM$\uparrow$ & LPIPS$\downarrow$
    & PSNR$\uparrow$ & SSIM$\uparrow$ & LPIPS$\downarrow$
    & PSNR$\uparrow$ & SSIM$\uparrow$ & LPIPS$\downarrow$
    & PSNR$\uparrow$ & SSIM$\uparrow$ & LPIPS$\downarrow$
    & PSNR$\uparrow$ & SSIM$\uparrow$ & LPIPS$\downarrow$ \\

    \midrule

    3D-GS
    & 17.08 & 0.598 & 0.321
    & 19.29 & 0.678 & 0.271
    & 21.16 & 0.746 & 0.231
    & 21.75 & 0.620 & 0.293
    & 24.71 & 0.729 & 0.229
    & 27.78 & 0.840 & 0.164 \\

    \midrule

    Long-LRM
    & 18.59 & 0.614 & 0.366
    & 19.44 & 0.651 & 0.334
    & 18.47 & 0.613 & 0.375
    & 21.08 & 0.484 & 0.445
    & 21.30 & 0.499 & 0.431
    & 19.82 & 0.484 & 0.457 \\

    iLRM
    & 18.58 & 0.631 & 0.385
    & 19.82 & 0.692 & 0.318
    & 19.22 & 0.696 & 0.319
    & 21.09 & 0.495 & 0.466
    & 21.60 & 0.522 & 0.444
    & 21.32 & 0.551 & 0.424 \\

    tttLRM
    & 19.27 & 0.660 & 0.304
    & 20.43 & 0.704 & 0.270
    & 20.67 & 0.728 & 0.256
    & 22.20 & 0.555 & 0.373
    & 23.02 & 0.600 & 0.344
    & 23.16 & 0.628 & 0.327 \\

    MVP$^\dagger$
    & \textbf{19.54} & 0.708 & 0.277
    & 21.24 & 0.761 & 0.221
    & 22.36 & \textbf{0.804} & \textbf{0.184}
    & 22.21 & 0.587 & 0.355
    & 23.72 & 0.656 & 0.302
    & 25.12 & 0.736 & 0.248 \\

    Ours$^\dagger$
    & 19.43 & \textbf{0.714} & \textbf{0.268}
    & \textbf{21.25} & \textbf{0.763} & \textbf{0.219}
    & \textbf{22.37} & 0.803 & 0.185
    & \textbf{22.67} & \textbf{0.607} & \textbf{0.341}
    & \textbf{24.11} & \textbf{0.674} & \textbf{0.284}
    & \textbf{25.73} & \textbf{0.760} & \textbf{0.227} \\

    \bottomrule
    \end{tabular}
    }

    \vspace{-5mm}
    
\end{table}

\clearpage

\begin{table}[!t]
    \centering
    
    \caption{
        Ablation study on consistency token initialization and image/token interaction designs.
    }
    
    \label{tab:main_ablations_on_model_design}

    \scriptsize
    \setlength{\tabcolsep}{3pt}
    \renewcommand{\arraystretch}{1.1}

    \resizebox{\textwidth}{!}{
        \begin{tabular}{@{}l l l l l ccc@{}}
        \toprule
        Consistency Token init.
        & Image Lower ($\times 4$)
        & Image Upper ($\times 8$)
        & Token Lower ($\times 4$)
        & Token Upper ($\times 8$)
        & PSNR$\uparrow$
        & SSIM$\uparrow$
        & LPIPS$\downarrow$ \\
        \midrule

        COLMAP point cloud
        & Self (View-wise)
        & Bicross
        & Self (Global)
        & Bicross
        & 23.87
        & 0.785
        & 0.229 \\

        Learned
        & Self (View-wise)
        & Bicross
        & Self (Global)
        & Bicross
        & 21.02
        & 0.639
        & 0.344 \\

        COLMAP point cloud
        & Self (View-wise)
        & Cross
        & Self (Global)
        & Self (Global)
        & 23.59
        & 0.777
        & 0.236 \\

        COLMAP point cloud
        & Self (View-wise)
        & Multi-view, Bicross
        & Self (Global)
        & Bicross
        & \textbf{24.69}
        & \textbf{0.809}
        & \textbf{0.205} \\

        \bottomrule
        \end{tabular}
    }

    \vspace{-3mm}
    
\end{table}

\begin{figure*}[!t]
    \centering
    \includegraphics[width=1.0\textwidth]{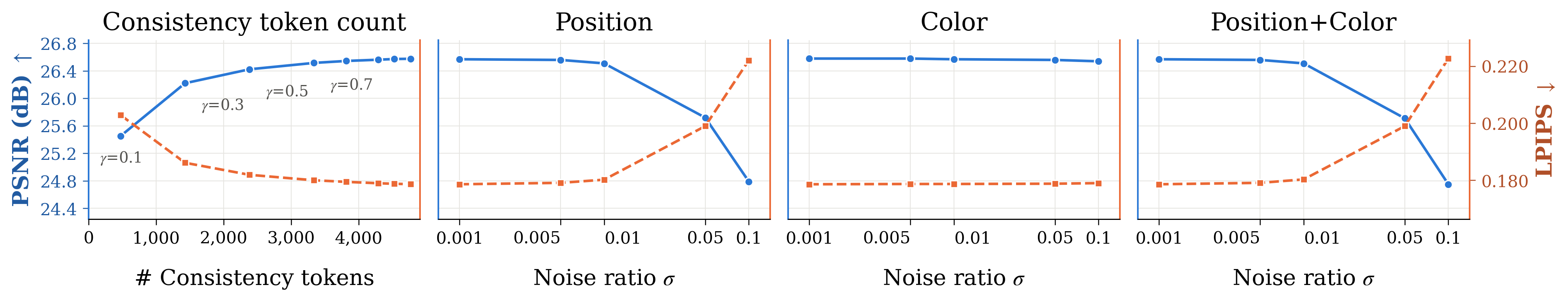}

    \vspace{-1.5mm}
    
    \caption{
        Robustness to the input point cloud. The leftmost panel shows PSNR and LPIPS against the number of consistency tokens, controlled by the sampling ratio $\gamma$. The remaining panels show both metrics under Gaussian noise on the point positions, colors, or both, with noise ratio $\sigma$ in log scale.
    }
    \label{fig:main_robustness_to_input_point_clouds}

    \vspace{-3.5mm}
    
\end{figure*}

\section{Analysis}
\label{sec:analysis}

\vspace{-2mm}

\subsection{Ablations on Model Design}
\label{sec:ablations_on_model_design}

\vspace{-2mm}

We ablate the design choices in \cref{tab:main_ablations_on_model_design}. All variants use a feature dimension of 384 and are trained on DL3DV-10K for 100K iterations with a batch size of 16, using 16 input views sampled at frame distances of 48 and 96. In the image branch, the first four blocks apply only view-wise self-attention, and the remaining eight interact with the consistency tokens through bidirectional cross-attention.

Initializing the consistency tokens as learned embeddings rather than from the point cloud reduces PSNR by 2.85 dB (rows 1 and 2), indicating the importance of explicit geometry. Restricting the cross-attention to a single direction, so that the consistency tokens are no longer updated by the image tokens, reduces PSNR by 0.28 dB (rows 1 and 3). Finally, replacing view-wise self-attention with multi-view attention in four of the upper eight blocks improves PSNR by 0.82 dB (rows 1 and 4), showing that the consistency tokens can be combined with multi-view attention for further gains.

\vspace{-2mm}

\subsection{Robustness to Input Point Clouds}

\vspace{-2mm}

We analyze how our model depends on the input point cloud, examining its sensitivity to the number of consistency tokens and to perturbations of the points from which they are constructed. Both analyses use the third-stage checkpoint of the posed setting with 32 input views on the DL3DV benchmark, and modify the input point cloud only at inference time without retraining.

\noindent\textbf{Number of consistency tokens.}
The leftmost panel of \cref{fig:main_robustness_to_input_point_clouds} plots reconstruction quality against the number of consistency tokens, with full results in \cref{tab:suppl_num_tokens_ablation}. We vary the token count through a sampling ratio $\gamma$, the fraction of point patches retained, where the full set ($\gamma = 1$) contains roughly 4.8K tokens. Both metrics remain nearly unchanged down to $\gamma = 0.5$ and decline noticeably only at $\gamma = 0.1$, with about 480 tokens, indicating that the model degrades gracefully with fewer points.

\noindent\textbf{Robustness to random perturbations.}
The remaining panels show reconstruction quality under perturbations of the input point cloud, with full results in \cref{tab:suppl_point_perturbation_ablation}. We add Gaussian noise to the coordinates and colors of the points, separately and jointly, with a standard deviation of $\sigma$ times the standard deviation of the point coordinates in each scene and the normalized color range, respectively. Under positional noise, both metrics remain nearly unchanged up to $\sigma = 0.01$ and degrade gradually beyond it, with PSNR still reaching 24.79 dB even at $\sigma = 0.1$. Color noise leaves both curves nearly flat, and joint perturbation follows the positional curve. This asymmetry suggests that the model relies primarily on point positions, consistent with the role of the consistency tokens as 3D anchors.

\begin{figure*}[!t]
    \centering
    \includegraphics[width=1.0\textwidth]{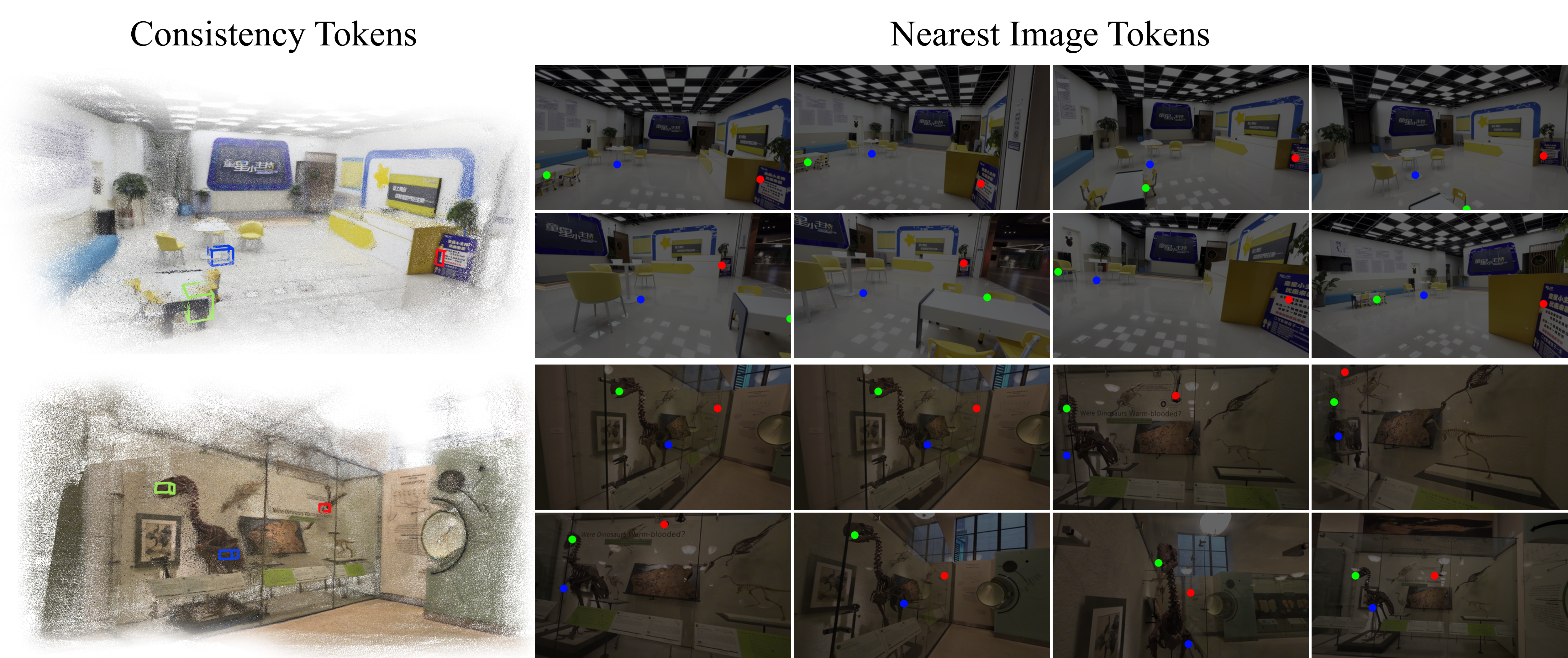}

    \vspace{-2mm}
    
    \caption{
        3D-2D correspondences. The leftmost column shows the reconstructed scenes with three consistency tokens highlighted by colored bounding boxes. The remaining columns mark the image tokens in different views that attend most strongly to each consistency token, in matching colors.
    }
    \label{fig:main_3d2d_correspondence}

    \vspace{-4.5mm}
    
\end{figure*}

\begin{figure*}[!t]
    \centering
    \includegraphics[width=1.0\textwidth]{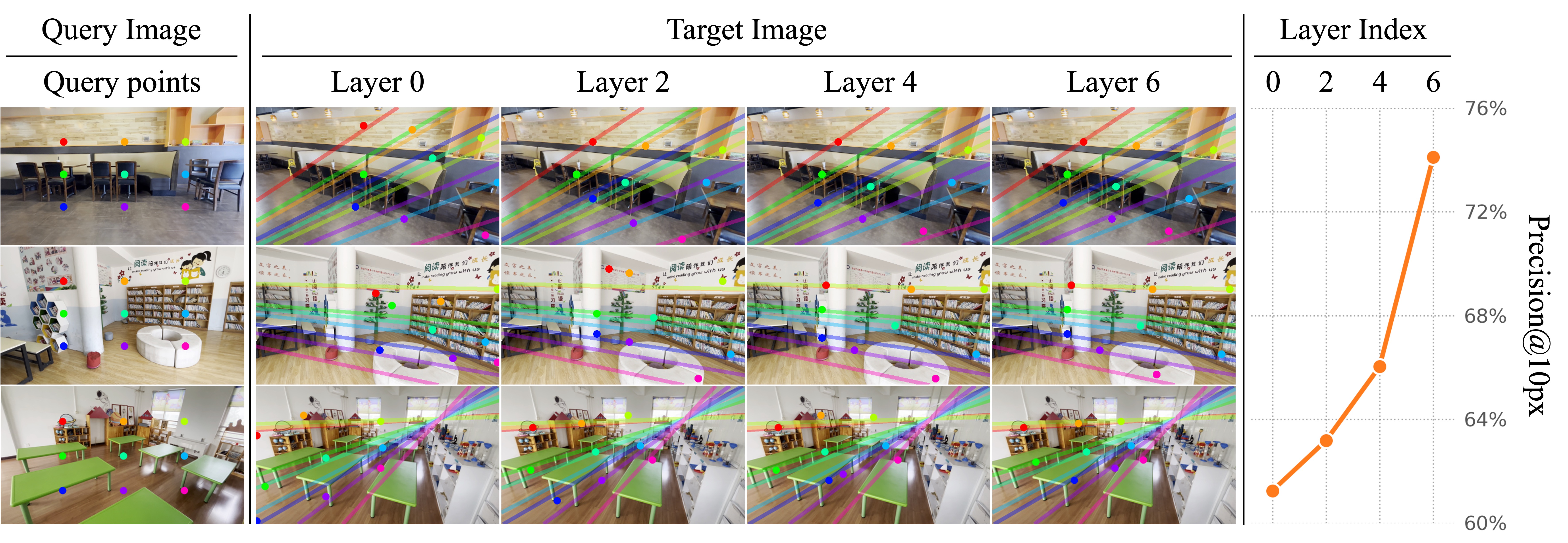}

    \vspace{-3mm}
    
    \caption{
        2D-2D correspondences. The leftmost column shows the query image with uniformly sampled query points, and the middle columns show the closest token in a target view and the epipolar line of each query at layers 0, 2, 4, and 6. The rightmost column reports correspondence precision.
    }
    \label{fig:main_2d2d_correspondence}

    \vspace{-6mm}

\end{figure*}

\vspace{-2mm}

\subsection{Emergent Correspondences}
\label{sec:emergent_correspondences}

\vspace{-2mm}

To examine how the consistency tokens establish correspondences, we analyze a separately trained variant of our model without multi-view attention, in which image tokens attend only to tokens within the same view and to the consistency tokens. The variant is trained in the posed setting with COLMAP point clouds, which are sparse and incomplete, using only a rendering loss. Any cross-view correspondence observed in its features must therefore be established through the consistency tokens.

\noindent\textbf{3D-2D correspondences.}
\cref{fig:main_3d2d_correspondence} visualizes three consistency tokens overlaid on the reconstructed scene, with the image tokens that attend to each of them most strongly, marked with matching colors. Although the 3D coordinates of the consistency tokens provide a strong geometric prior, they do not trivially solve cross-view matching, since the model receives no per-pixel depth and must resolve the depth ambiguity along each camera ray on its own. Despite this ambiguity, the image tokens most attended by each consistency token correspond to the same scene region across viewpoints. This grounding also yields correspondences between image tokens, which we examine next.

\noindent\textbf{2D-2D correspondences.}
\cref{fig:main_2d2d_correspondence} examines the correspondences between image tokens across viewpoints. Following Probe3D~\cite{el2024probing}, for each query point uniformly sampled from a reference image, we identify the most similar image token in a target view and measure precision against ground-truth correspondences obtained from depth maps and camera parameters (see \cref{sec:suppl_2d_2d_correspondence_evaluation}). As tokens pass through the network, the matches progressively align with the epipolar lines, and Precision@10px increases from 61.3\% at layer 0 to 74.1\% at layer 6. Since image tokens in this variant exchange information across views only through the consistency tokens, these correspondences emerge from the routing mechanism, which draws image tokens observing the same 3D region to common anchors.

\vspace{-3mm}

\section{Conclusion}
\label{sec:conclusion}

\vspace{-3mm}

We introduced 3D consistency tokens, which encode scene point clouds as shared 3D anchors for establishing cross-view correspondences in feedforward Gaussian reconstruction. Since Gaussians are decoded from image tokens rather than the anchors, the model maintains dense scene coverage even with sparse or incomplete input geometry. Using point clouds from both COLMAP and geometry foundation models, our method improves over prior feedforward models on DL3DV. With COLMAP point clouds, it also achieves competitive zero-shot results on Tanks \& Temples and Mip-NeRF 360. Finally, a variant without multi-view attention demonstrates that cross-view correspondences can emerge progressively through the consistency tokens, even with sparse and incomplete point clouds.

\clearpage

\begin{ack}
This work was supported by Samsung Research Funding \& Incubation Center of Samsung Electronics under Project Number SRFC-IT2401-01. This work was supported by the Institute of Information \& Communications Technology Planning \& Evaluation (IITP) grant funded by the Korea government (MSIT) under the following projects: (No. RS-2024-00457882, AI Research Hub Project); (No. RS-2025-25441838, Development of a human foundation model for human-centric universal artificial intelligence and training of personnel); and (No. RS-2026-25517417, Development of Compression, Reconstruction, and Rendering Technologies for Free-viewpoint Media). This research was supported by the MSIT (Ministry of Science and ICT), Korea, under the Global Research Support Program in the Digital Field program (RS-2024-00436680) supervised by the IITP. This project is supported by Microsoft Research Asia. This research was supported by Basic Science Research Program through the National Research Foundation of Korea (NRF) funded by the Ministry of Education (No. RS-2025-25433644).
\end{ack}

{\small
\bibliographystyle{plainnat}  
\bibliography{neurips_2026}
}

\clearpage


\appendix
\crefalias{section}{appendix}
\crefalias{subsection}{subappendix}

\begin{table}[!t]
    \centering

    \caption{
        Ablation on the number of consistency tokens. We vary the sampling ratio ($\gamma$) that determines the fraction of point patches retained when constructing the consistency tokens, and report the resulting number of consistency tokens (mean\,$\pm$\,std over scenes), and reconstruction quality. The full ratio ($\gamma=1.00$) corresponds to the setting used in the main experiments.
    }

    \label{tab:suppl_num_tokens_ablation}

    \renewcommand{\arraystretch}{1.1}

    \resizebox{\textwidth}{!}{
        \begin{tabular}{@{}l cccccccc@{}}
        \toprule
        Metric
        & $\gamma=0.10$ & $\gamma=0.30$ & $\gamma=0.50$ & $\gamma=0.70$
        & $\gamma=0.80$ & $\gamma=0.90$ & $\gamma=0.95$ & $\gamma=\textbf{1.00}$ \\
        \midrule

        \# Tokens (mean\,$\pm$\,std)
        & 477\,$\pm$\,197
        & 1{,}431\,$\pm$\,592
        & 2{,}385\,$\pm$\,987
        & 3{,}339\,$\pm$\,1{,}382
        & 3{,}816\,$\pm$\,1{,}579
        & 4{,}293\,$\pm$\,1{,}776
        & 4{,}531\,$\pm$\,1{,}875
        & \textbf{4{,}770\,$\pm$\,1{,}974} \\

        PSNR\,$\uparrow$
        & 25.45 & 26.22 & 26.42 & 26.52
        & 26.55 & 26.56 & 26.57 & \textbf{26.58} \\

        SSIM\,$\uparrow$
        & 0.834 & 0.852 & 0.857 & 0.859
        & 0.860 & 0.860 & 0.860 & \textbf{0.860} \\

        LPIPS\,$\downarrow$
        & 0.203 & 0.186 & 0.182 & 0.180
        & 0.179 & 0.179 & 0.179 & \textbf{0.179} \\

        \bottomrule
        \end{tabular}
    }

    \vspace{-4mm}

\end{table}

\begin{table}[!t]
    \centering

    \caption{
        Robustness to point perturbations. We perturb the points used to construct each consistency token at test time and report rendering quality across noise ratios. Position perturbation adds Gaussian noise scaled by the per-scene coordinate std ($\sigma = \text{ratio} \cdot \text{std}(xyz)$), while color perturbation adds Gaussian noise to normalized RGB values ($\sigma = \text{ratio}$) followed by clipping to [0, 1].
    }

    \label{tab:suppl_point_perturbation_ablation}

    \renewcommand{\arraystretch}{1.1}

    \resizebox{\textwidth}{!}{
        \begin{tabular}{@{}l ccc ccc ccc ccc ccc@{}}
        \toprule
        \multirow{2}{*}{Target}
        & \multicolumn{3}{c}{$\sigma = 0.001$}
        & \multicolumn{3}{c}{$\sigma = 0.005$}
        & \multicolumn{3}{c}{$\sigma = 0.01$}
        & \multicolumn{3}{c}{$\sigma = 0.05$}
        & \multicolumn{3}{c}{$\sigma = 0.1$} \\
        \cmidrule(lr){2-4}\cmidrule(lr){5-7}\cmidrule(lr){8-10}\cmidrule(lr){11-13}\cmidrule(lr){14-16}
        & PSNR$\uparrow$ & SSIM$\uparrow$ & LPIPS$\downarrow$
        & PSNR$\uparrow$ & SSIM$\uparrow$ & LPIPS$\downarrow$
        & PSNR$\uparrow$ & SSIM$\uparrow$ & LPIPS$\downarrow$
        & PSNR$\uparrow$ & SSIM$\uparrow$ & LPIPS$\downarrow$
        & PSNR$\uparrow$ & SSIM$\uparrow$ & LPIPS$\downarrow$ \\
        \midrule

        Position
        & 26.57 & 0.860 & 0.179
        & 26.56 & 0.860 & 0.179
        & 26.51 & 0.859 & 0.180
        & 25.72 & 0.834 & 0.199
        & 24.79 & 0.804 & 0.222 \\

        Color
        & 26.58 & 0.860 & 0.179
        & 26.58 & 0.860 & 0.179
        & 26.57 & 0.860 & 0.179
        & 26.56 & 0.860 & 0.179
        & 26.54 & 0.860 & 0.179 \\

        Position+Color
        & 26.57 & 0.860 & 0.179
        & 26.56 & 0.860 & 0.179
        & 26.51 & 0.859 & 0.180
        & 25.71 & 0.834 & 0.199
        & 24.75 & 0.804 & 0.223 \\

        \bottomrule
        \end{tabular}
    }

    \vspace{-4mm}

\end{table}

\begin{table}[!t]
    \centering

    \caption{
        Unposed results on the DL3DV benchmark with varying view counts. Results for 3D-GS, AnySplat, WorldMirror, and Selfi are taken from Selfi. For DA3-GS and our models, results are averaged over ten view-sampling windows per scene with randomly chosen starting positions, and the bottom group reports results for windows starting at the first frame. $^\dagger$View-dependent opacity.
    }

    \label{tab:suppl_unposed_varying_lengths}

    \scriptsize
    \setlength{\tabcolsep}{3pt}
    \renewcommand{\arraystretch}{1.1}

    \resizebox{\textwidth}{!}{
        \begin{tabular}{@{}l ccc ccc ccc ccc@{}}
        \toprule
        \multirow{2}{*}{Method}
        & \multicolumn{3}{c}{Short (6 Views)}
        & \multicolumn{3}{c}{Medium (12 Views)}
        & \multicolumn{3}{c}{Long (24 Views)}
        & \multicolumn{3}{c}{Longer (36 Views)} \\
        \cmidrule(lr){2-4}\cmidrule(lr){5-7}\cmidrule(lr){8-10}\cmidrule(lr){11-13}
        & PSNR$\uparrow$ & SSIM$\uparrow$ & LPIPS$\downarrow$
        & PSNR$\uparrow$ & SSIM$\uparrow$ & LPIPS$\downarrow$
        & PSNR$\uparrow$ & SSIM$\uparrow$ & LPIPS$\downarrow$
        & PSNR$\uparrow$ & SSIM$\uparrow$ & LPIPS$\downarrow$ \\
        \midrule

        3D-GS
        & 25.63 & 0.837 & 0.198
        & 27.92 & 0.879 & 0.167
        & 27.97 & 0.877 & 0.174
        & 28.47 & 0.887 & 0.169 \\
        \midrule

        AnySplat
        & 18.84 & 0.566 & 0.294
        & 18.16 & 0.529 & 0.332
        & 17.41 & 0.487 & 0.376
        & 17.25 & 0.472 & 0.396 \\

        WorldMirror
        & 21.76 & 0.738 & 0.216
        & 20.79 & 0.688 & 0.262
        & 19.56 & 0.606 & 0.324
        & 19.24 & 0.600 & 0.341 \\

        Selfi$^\dagger$
        & 24.94 & 0.844 & 0.156
        & 22.96 & 0.784 & 0.209
        & 21.58 & 0.730 & 0.250
        & 19.97 & 0.663 & 0.311 \\

        DA3-GS
        & 25.35 & 0.834 & 0.148
        & 23.89 & 0.799 & 0.178
        & 22.12 & 0.744 & 0.223
        & 21.23 & 0.711 & 0.250 \\

        VGGT + Ours$^\dagger$
        & 26.73 & 0.850 & 0.137
        & 25.65 & 0.828 & 0.156
        & 23.37 & 0.768 & 0.210
        & 21.96 & 0.723 & 0.254 \\

        DA3 + Ours$^\dagger$
        & \textbf{27.05} & \textbf{0.859} & \textbf{0.136}
        & \textbf{25.90} & \textbf{0.839} & \textbf{0.154}
        & \textbf{23.57} & \textbf{0.780} & \textbf{0.207}
        & \textbf{22.15} & \textbf{0.736} & \textbf{0.249} \\
        \midrule

        DA3-GS
        & 26.70 & 0.869 & 0.122
        & 24.74 & 0.829 & 0.158
        & 22.54 & 0.759 & 0.211
        & 21.35 & 0.715 & 0.248 \\

        VGGT + Ours$^\dagger$
        & 28.09 & 0.883 & \textbf{0.114}
        & 26.60 & 0.860 & \textbf{0.134}
        & 23.99 & 0.791 & 0.191
        & 22.29 & 0.734 & 0.241 \\

        DA3 + Ours$^\dagger$
        & \textbf{28.38} & \textbf{0.890} & \textbf{0.114}
        & \textbf{26.83} & \textbf{0.867} & 0.135
        & \textbf{24.17} & \textbf{0.801} & \textbf{0.189}
        & \textbf{22.50} & \textbf{0.749} & \textbf{0.237} \\

        \bottomrule
        \end{tabular}
    }

    \vspace{-4mm}

\end{table}

\begin{table}[!t]
    \centering

    \caption{
        Unposed results on the DL3DV benchmark with varying view overlaps. Results for 3D-GS, AnySplat, Flare, WorldMirror, and Selfi are taken from Selfi. For DA3-GS and our models, results are averaged over ten view-sampling windows per scene with randomly chosen starting positions, and the bottom group reports results for windows starting at the first frame. $^\dagger$View-dependent opacity.
    }

    \label{tab:suppl_unposed_varying_overlaps}

    \scriptsize
    \setlength{\tabcolsep}{3pt}
    \renewcommand{\arraystretch}{1.1}

    \resizebox{\textwidth}{!}{
        \begin{tabular}{@{}l ccc ccc ccc ccc@{}}
        \toprule
        \multirow{2}{*}{Method}
        & \multicolumn{3}{c}{Small (Sparse)}
        & \multicolumn{3}{c}{Medium (Regular)}
        & \multicolumn{3}{c}{Large (Dense)}
        & \multicolumn{3}{c}{Average} \\
        \cmidrule(lr){2-4}\cmidrule(lr){5-7}\cmidrule(lr){8-10}\cmidrule(lr){11-13}
        & PSNR$\uparrow$ & SSIM$\uparrow$ & LPIPS$\downarrow$
        & PSNR$\uparrow$ & SSIM$\uparrow$ & LPIPS$\downarrow$
        & PSNR$\uparrow$ & SSIM$\uparrow$ & LPIPS$\downarrow$
        & PSNR$\uparrow$ & SSIM$\uparrow$ & LPIPS$\downarrow$ \\
        \midrule

        3D-GS
        & 19.58 & 0.662 & 0.351
        & 25.55 & 0.836 & 0.200
        & 25.63 & 0.837 & 0.198
        & 23.95 & 0.779 & 0.250 \\
        \midrule

        AnySplat
        & 11.97 & 0.325 & 0.517
        & 14.01 & 0.384 & 0.444
        & 18.84 & 0.566 & 0.294
        & 14.94 & 0.425 & 0.418 \\

        Flare
        & 13.86 & 0.322 & 0.514
        & 15.26 & 0.371 & 0.428
        & 18.93 & 0.536 & 0.242
        & 16.02 & 0.410 & 0.395 \\

        WorldMirror
        & 14.98 & 0.464 & 0.436
        & 17.03 & 0.550 & 0.357
        & 21.76 & 0.738 & 0.216
        & 17.92 & 0.584 & 0.336 \\

        Selfi$^\dagger$
        & 19.46 & \textbf{0.728} & \textbf{0.258}
        & 22.52 & \textbf{0.805} & 0.190
        & 24.94 & 0.844 & 0.156
        & 22.30 & \textbf{0.792} & 0.201 \\

        DA3-GS
        & 21.13 & 0.686 & 0.274
        & 23.31 & 0.770 & 0.200
        & 25.35 & 0.834 & 0.148
        & 23.26 & 0.763 & 0.207 \\

        VGGT + Ours$^\dagger$
        & 21.70 & 0.687 & 0.271
        & 24.35 & 0.782 & 0.187
        & 26.73 & 0.850 & 0.137
        & 24.26 & 0.773 & 0.198 \\

        DA3 + Ours$^\dagger$
        & \textbf{21.85} & 0.699 & 0.269
        & \textbf{24.61} & 0.793 & \textbf{0.185}
        & \textbf{27.05} & \textbf{0.859} & \textbf{0.136}
        & \textbf{24.50} & 0.784 & \textbf{0.197} \\
        \midrule

        DA3-GS
        & 22.03 & 0.718 & 0.244
        & 24.43 & 0.810 & 0.170
        & 26.70 & 0.869 & 0.122
        & 24.39 & 0.799 & 0.179 \\

        VGGT + Ours$^\dagger$
        & 22.82 & 0.726 & 0.234
        & 25.79 & 0.826 & \textbf{0.155}
        & 28.09 & 0.883 & \textbf{0.114}
        & 25.57 & 0.812 & 0.168 \\

        DA3 + Ours$^\dagger$
        & \textbf{23.02} & \textbf{0.738} & \textbf{0.232}
        & \textbf{25.96} & \textbf{0.835} & \textbf{0.155}
        & \textbf{28.38} & \textbf{0.890} & \textbf{0.114}
        & \textbf{25.79} & \textbf{0.821} & \textbf{0.167} \\

        \bottomrule
        \end{tabular}
    }

    \vspace{-3mm}
\end{table}

\section{Additional Quantitative Results}
\label{sec:suppl_additional_quantitative_results}

\vspace{-3mm}

\noindent\textbf{Number of consistency tokens.}
\cref{tab:suppl_num_tokens_ablation} reports the full token-count ablation in the posed setting on DL3DV with 32 context views. Reconstruction quality is nearly unchanged down to $\gamma=0.5$, with half the tokens, and the model still reaches 25.45 dB PSNR with about 480 tokens at $\gamma=0.1$.

\noindent\textbf{Robustness to point perturbations.}
\cref{tab:suppl_point_perturbation_ablation} reports the full results of the perturbation experiment in the same setting. The model is insensitive to color noise at all levels and to position noise up to $\sigma=0.01$, and it maintains competitive quality even under the strongest position noise.

\noindent\textbf{Unposed reconstruction across varying view counts.}
\cref{tab:suppl_unposed_varying_lengths} reports unposed results following the Selfi~\cite{deng2025selfi} protocol described in \cref{sec:suppl_unposed_selfi}. The middle group of the table reports the results averaged over all scenes and ten windows per scene, and the bottom group those for windows starting at the first frame. Under the averaged evaluation, our model with DA3 point clouds achieves the best scores among feedforward methods on all metrics and view counts. It also outperforms DA3-GS, which shares the same frozen DA3 backbone, by up to 2.01 dB, and exceeds the optimization-based 3D-GS reference at the trained 6-view setting. As the number of views grows beyond the training horizon, all feedforward methods degrade and fall behind 3D-GS, although our model remains the strongest among them. Our model with VGGT point clouds also outperforms DA3-GS in PSNR and SSIM at every view count, indicating that the gains do not simply stem from the geometry of DA3.

\noindent\textbf{Unposed reconstruction across varying view overlaps.}
\cref{tab:suppl_unposed_varying_overlaps} varies the overlap between 6 input views, with the averaged results in the middle group and the first-frame results in the bottom group. Under the averaged evaluation, our model with DA3 point clouds achieves the best PSNR among feedforward methods at every overlap level and the best LPIPS at medium and large overlaps, while Selfi attains higher SSIM at small and medium overlaps and lower LPIPS at small overlap. Relative to the optimization-based 3D-GS reference, our model is ahead by 2.27 dB at small overlap and 1.42 dB at large overlap, while 3D-GS achieves higher PSNR and SSIM at medium overlap. Compared with DA3-GS, our model performs better on all metrics at every overlap level, and the same holds when it takes VGGT point clouds. The first-frame results in the bottom group show the same trend.

\vspace{-2mm}

\section{Training and Evaluation Details}
\label{sec:suppl_training_and_evaluation_details}

\vspace{-2mm}

This section details the posed setting (\cref{tab:main_posed_hr,tab:main_posed_mixed,tab:main_posed_mixed_zeroshot}) and the unposed settings following YoNoSplat (\cref{tab:main_unposed_yonosplat}) and Selfi (\cref{tab:suppl_unposed_varying_lengths,tab:suppl_unposed_varying_overlaps}), with the training hyperparameters summarized in \cref{tab:suppl_additional_training_details}.

\vspace{-2mm}

\subsection{Posed Setting}
\label{sec:suppl_posed}

\vspace{-2mm}

\noindent\textbf{Training.}
We train on DL3DV-10K with COLMAP point clouds and ground-truth cameras in three stages, increasing the resolution from $256\times448$ to $544\times960$ and finally cycling the number of context views among 16, 32, 64, and 128. We undistort the 960P images and exclude scenes that contain fewer than 128 views or whose SfM point clouds are missing or contain fewer than 10K points, leaving 9,592 scenes. Images are resized with a Lanczos filter and upsampled to $544\times960$ in the later stages so that the resolution is divisible by the patch size of 16. Each sample is transformed into a canonical frame defined by the averaged orientation and mean position of the context cameras, and scaled so that the farthest context camera lies at unit distance from the origin.

\noindent\textbf{Evaluation.}
We follow the protocol of Long-LRM~\cite{ziwen2025longlrm} and MVP~\cite{kang2026mvp}. Every eighth frame is a target view, and the target views are fixed across all context view counts. The model takes ground-truth cameras and the COLMAP points observed by the context views, normalized as in training.

On DL3DV, we use the 140 benchmark scenes, undistorted following Long-LRM. Images are rescaled to the training resolution of $544\times960$, where all metrics are computed. Context views for 16, 32, 64, and 128 views are the k-means indices provided by Long-LRM. For Table~2, we use k-means indices for 40 views and evenly spaced views for 48 views, sampled uniformly from the non-target frames.

For Tanks \& Temples, we use the train and truck scenes. Images are downscaled to a height of 544, preserving the aspect ratio, and center-cropped to $544\times960$. Context views are the Long-LRM k-means indices for 32 views and evenly spaced views for 64 and 128 views, following MVP.

For Mip-NeRF 360, we use all nine scenes. Images are downscaled to a width of 960, preserving the aspect ratio, and center-cropped to $544\times960$. Context views are evenly spaced, and stump and treehill are excluded at 128 views because they have fewer than 128 non-target frames.

\begin{table}[!t]
    \centering
    \caption{Summary of training hyperparameters. Both unposed settings share the posed Stage 1.}
    \label{tab:suppl_additional_training_details}

    \scriptsize
    \setlength{\tabcolsep}{4pt}
    \renewcommand{\arraystretch}{1.0}

    \resizebox{\textwidth}{!}{
        \begin{tabular}{c l ccc}
        \toprule
        Setting & Config & Stage 1 & Stage 2 & Stage 3 \\
        \midrule

        \multirow{15}{*}{\rotatebox[origin=c]{90}{\shortstack{Posed\\(\cref{tab:main_posed_hr,tab:main_posed_mixed,tab:main_posed_mixed_zeroshot})}}}
        & Point cloud         & COLMAP             & COLMAP             & COLMAP \\
        & Optimizer           & AdamW              & AdamW              & AdamW \\
        & Scheduler           & Cosine             & Cosine             & Cosine \\
        & Peak LR             & $2 \times 10^{-4}$ & $2 \times 10^{-5}$ & $2 \times 10^{-5}$ \\
        & Minimum LR          & $2 \times 10^{-5}$ & $2 \times 10^{-6}$ & $2 \times 10^{-6}$ \\
        & Beta                & [0.9, 0.95]        & [0.9, 0.95]        & [0.9, 0.95] \\
        & Weight decay        & 0.05               & 0.05               & 0.05 \\
        & Warmup iters        & 2,000              & 600                & 400 \\
        & Resolution          & $256 \times 448$   & $544 \times 960$   & $544 \times 960$ \\
        & Training iters      & 120,000            & 60,000             & 8,000 \\
        & Context interval    & 64--128            & Full interval      & Full interval \\
        & \# Context views    & 32                 & 32                 & \{16, 32, 64, 128\} \\
        & \# Target views     & 8                  & 8                  & \{6, 6, 6, 2\} \\
        & \# GPU              & 8                  & 32                 & 32 \\
        & Per-GPU batch size  & 32                 & 2                  & \{8, 4, 2, 1\} \\
        \midrule

        \multirow{15}{*}{\rotatebox[origin=c]{90}{\shortstack{Unposed\\(\cref{tab:main_unposed_yonosplat})}}}
        & Point cloud         & \multirow{15}{*}{Posed Stage 1} & COLMAP             & DA3-Giant \\
        & Optimizer           &                    & AdamW              & AdamW \\
        & Scheduler           &                    & Cosine             & Cosine \\
        & Peak LR             &                    & $1 \times 10^{-4}$ & $2 \times 10^{-5}$ \\
        & Minimum LR          &                    & $1 \times 10^{-5}$ & $2 \times 10^{-6}$ \\
        & Beta                &                    & [0.9, 0.95]        & [0.9, 0.95] \\
        & Weight decay        &                    & 0.05               & 0.05 \\
        & Warmup iters        &                    & 3,000              & 200 \\
        & Resolution          &                    & $224 \times 224$   & $224 \times 224$ \\
        & Training iters      &                    & 60,000             & 10,000 \\
        & Context interval    &                    & \{30--50, 50--100, 100--150, 150--200\} & \{30--50, 50--100, 100--150, 150--200\} \\
        & \# Context views    &                    & \{6, 12, 24, 32\}  & \{6, 12, 24, 32\} \\
        & \# Target views     &                    & 6                  & 6 \\
        & \# GPU              &                    & 8                  & 8 \\
        & Per-GPU batch size  &                    & \{32, 16, 8, 8\}   & \{32, 16, 8, 8\} \\
        \midrule

        \multirow{15}{*}{\rotatebox[origin=c]{90}{\shortstack{Unposed\\(\cref{tab:suppl_unposed_varying_lengths,tab:suppl_unposed_varying_overlaps})}}}
        & Point cloud         & \multirow{15}{*}{Posed Stage 1} & VGGT / DA3-Giant   & \multirow{15}{*}{--} \\
        & Optimizer           &                    & AdamW              & \\
        & Scheduler           &                    & Cosine             & \\
        & Peak LR             &                    & $2 \times 10^{-5}$ & \\
        & Minimum LR          &                    & $2 \times 10^{-7}$ & \\
        & Beta                &                    & [0.9, 0.95]        & \\
        & Weight decay        &                    & 0.05               & \\
        & Warmup iters        &                    & 200                & \\
        & Resolution          &                    & $294 \times 518$   & \\
        & Training iters      &                    & 20,000             & \\
        & Context interval    &                    & 20--60             & \\
        & \# Context views    &                    & 6                  & \\
        & \# Target views     &                    & 5                  & \\
        & \# GPU              &                    & 4                  & \\
        & Per-GPU batch size  &                    & 32                 & \\
        \bottomrule
        \end{tabular}
    }

    \vspace{-6mm}

\end{table}

\vspace{-2mm}

\subsection{Unposed Setting (YoNoSplat Protocol)}
\label{sec:suppl_unposed_yonosplat}

\vspace{-2mm}

\noindent\textbf{Training.}
Following the $224\times224$ setup of YoNoSplat~\cite{ye2025yonosplat}, images at $480\times270$ are downscaled to a height of 224 and center-cropped to $224\times224$. Stage 2 finetunes the Stage 1 model with a newly initialized Gaussian head, using spherical harmonics of degree 0 and view-independent opacity, on COLMAP points visible in the context views with ground-truth cameras. The number of context views is cycled among 6, 12, 24, and 32 with 6 target views. Each sample is normalized in a canonical frame defined by the averaged orientation of the context cameras, with the origin at the median of the visible points, and scaled by the inverse of the 90th-percentile point distance from the origin. Stage 3 replaces the COLMAP inputs with the predictions of the frozen DA3-Giant, obtained in a single pass over the context and target views and normalized in the same way. Since DA3 is not finetuned, each $224\times224$ image is upsampled to $504\times504$, the resolution at which DA3 was trained. A point cloud is obtained by back-projecting the predicted depth of each context view, subsampled to $252\times252$. Among these points, the 5\% least confident are removed, and the rest are randomly subsampled so that the total number of points grows with the square root of the number of context views.

\noindent\textbf{Evaluation.}
We use the 140 benchmark scenes with 6, 12, or 24 context views and 8 target views per scene, following the YoNoSplat indices. The official distorted images at $480\times270$ are downscaled to a height of 224 and center-cropped to $224\times224$. Without ground-truth poses and intrinsics, DA3 predicts the context cameras and points from the context views alone. The target cameras are obtained from a second DA3 pass on the context and target views together, and aligned to the first pass using the context cameras predicted in both passes. Following YoNoSplat, each target pose is refined by evaluation-time pose alignment (EPA) for 100 steps with the Gaussians fixed. With ground-truth poses and intrinsics, the cameras and the points come from COLMAP. The model and weights are the same as in the unposed evaluation, and only the input differs.

\vspace{-2mm}

\subsection{Unposed Setting (Selfi Protocol)}
\label{sec:suppl_unposed_selfi}

\vspace{-2mm}

\noindent\textbf{Training.}
Following the setup of Selfi~\cite{deng2025selfi}, we finetune the Stage 1 model with 6 context and 5 target views, using a frozen VGGT or DA3-Giant backbone. The model takes context images at $288\times512$ and renders target views at $294\times518$. The backbone takes the same views, resized from the original images to $294\times518$ for VGGT and $280\times504$ for DA3. A point cloud is obtained by back-projecting the predicted depth of each context view. The predicted cameras and points are centered at the mean position of the predicted context cameras and scaled to place the farthest context camera at unit distance from the origin. The 5\% least confident points are removed, and the rest are randomly subsampled so that the total number of points grows with the square root of the number of context views. The target cameras are obtained from a second backbone pass on the context and target views together, and scaled to match the context cameras of the first pass.

\noindent\textbf{Evaluation.}
For each test scene, we sample a window of $2N-1$ frames at a uniform frame stride $s$ and assign them alternately to context and target views, starting and ending with a context view. This yields $N$ context views and $N-1$ target views, each lying midway between two consecutive context views. For varying view counts, we use $N \in \{6, 12, 24, 36\}$ with $s = 2$, i.e., windows spanning 21, 45, 93, and 141 frames. For varying view overlaps, we fix $N = 6$ and set $s$ to 2, 4, and 8 for the Large (Dense), Medium (Regular), and Small (Sparse) settings, respectively, so that consecutive context views are 4, 8, and 16 frames apart and the windows span 21, 41, and 81 frames. In our initial evaluation, each window started at the first frame of the sequence. Since the results can depend on where the window is placed, we further draw ten windows per scene with starting positions sampled uniformly from all valid positions, using fixed random seeds and the same windows for all methods.

\vspace{-2mm}

\section{2D--2D Correspondence Evaluation Details}
\label{sec:suppl_2d_2d_correspondence_evaluation}

\vspace{-2mm}

We evaluate the geometric consistency of the learned image-token features using a Probe3D-style correspondence protocol~\cite{el2024probing}. Given a pair of views, we extract per-view feature maps from each layer of our model and estimate correspondences between the two images using cosine nearest-neighbor matching in feature space. Following Probe3D, we 
filter the matches with Lowe's ratio test~\cite{lowe2004distinctive} to retain strong, unique correspondences and reduce noisy matches, ranking the correspondences by ratio score and keeping the top 1{,}000. 
We then report Precision@10px, which measures the fraction of retained 
correspondences whose 2D reprojection error is within 10 pixels of the 
geometry-derived ground truth. Ground-truth correspondences are 
obtained by back-projecting query points from the reference view into 
3D using the dense depth map and reprojecting them into the target view.
Although our framework supports both pose-free and posed settings, we 
use the posed variant for this evaluation, as Probe3D itself is 
conducted under a posed setting.

\noindent\textbf{Dataset.}
We use ScanNet++~v2~\cite{yeshwanth2023scannet++} as it provides 
sufficiently long sequences along with camera poses, intrinsics, and 
dense depth maps. We use the version processed by the WAI dataset 
preprocessing pipeline of MapAnything~\cite{keetha2025mapanything}.

\noindent\textbf{Feature extraction.}
We feed 32 views jointly into our model and extract one feature map 
per input view at each layer. We store these layer-wise feature maps 
and evaluate them pairwise under the geometric consistency criterion 
described above. This setting examines whether 2D--2D correspondences 
become consistent in an emergent manner through our 3D consistency 
tokens, without relying on explicit dense cross-view attention between 
image tokens.

\vspace{-2mm}

\section{Additional Qualitative Results}
\label{sec:suppl_additional_qualitative_comparisons}

\vspace{-2mm}

\begin{figure*}[h]
    \centering
    \includegraphics[width=1.0\textwidth]{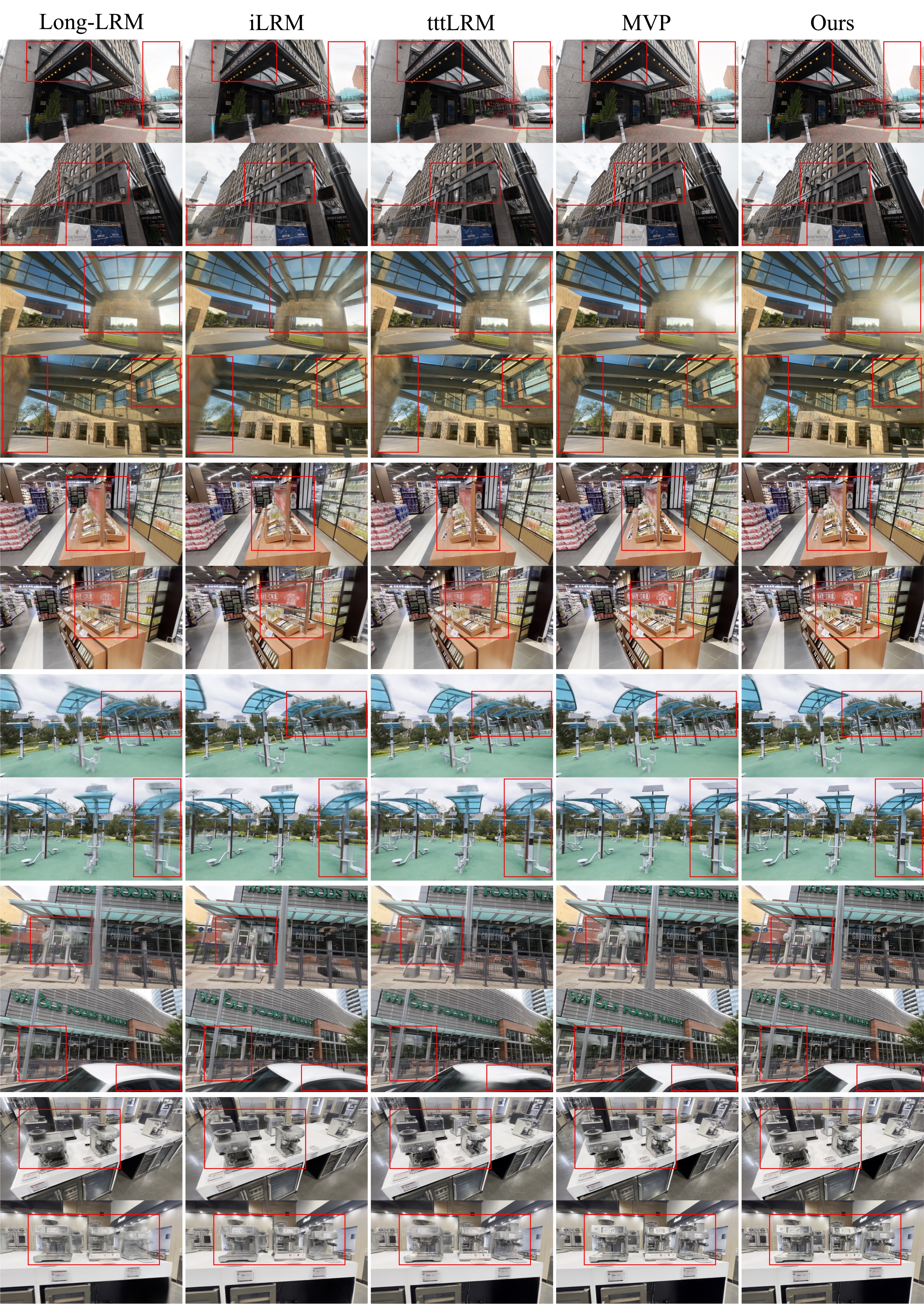}
    \caption{
        Qualitative comparisons on the high-resolution DL3DV test set.
    } 
    \label{fig:suppl_color_rendering}
    
\end{figure*}

\begin{figure*}[h]
    \centering
    \includegraphics[width=1.0\textwidth]{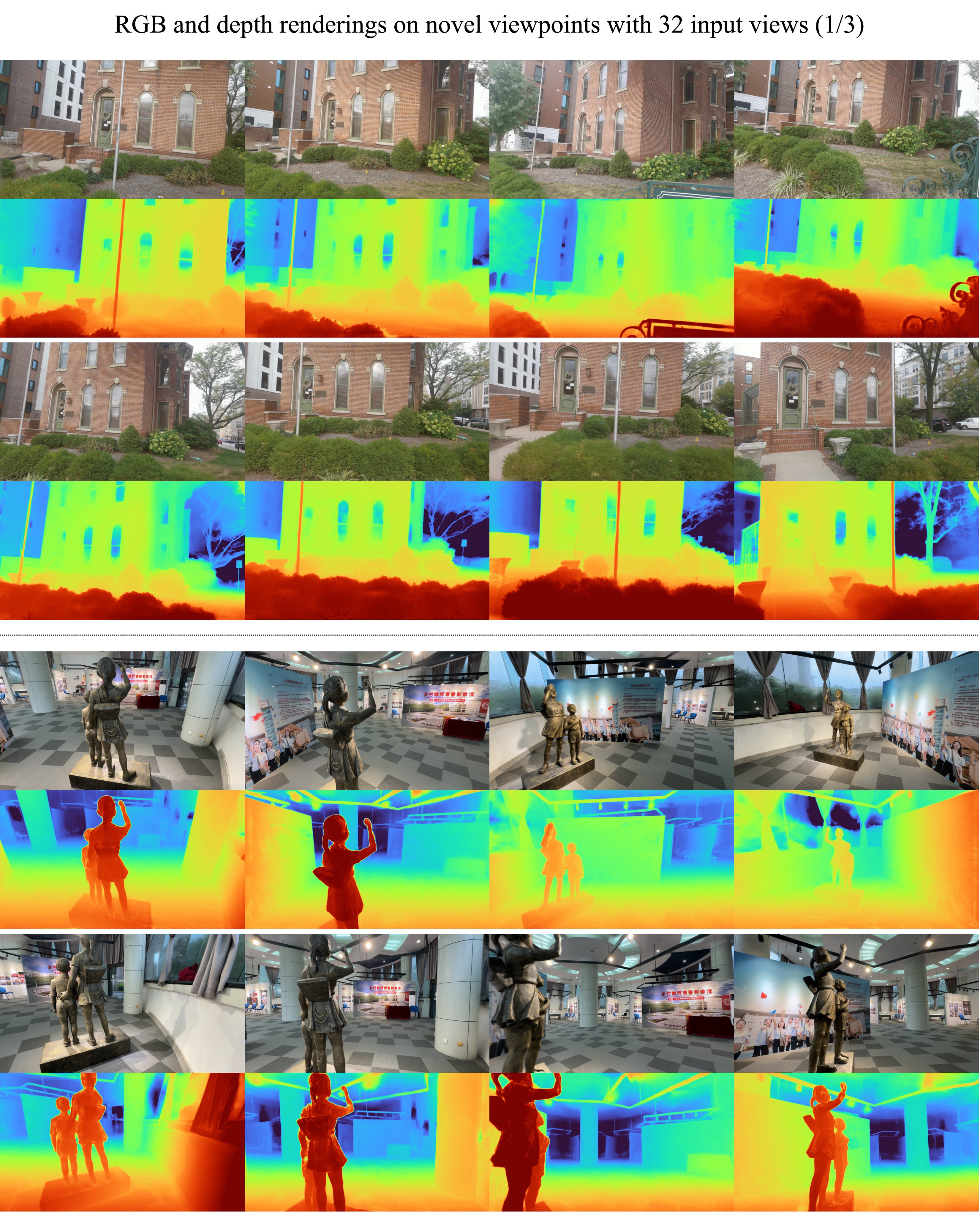}
    \caption{
        Additional qualitative results of RGB and depth renderings on novel viewpoints with 32 input views (1/3) from the DL3DV test set. 
    } 
    \label{fig:suppl_depth_rendering_1of3}
    
\end{figure*}

\begin{figure*}[h]
    \centering
    \includegraphics[width=1.0\textwidth]{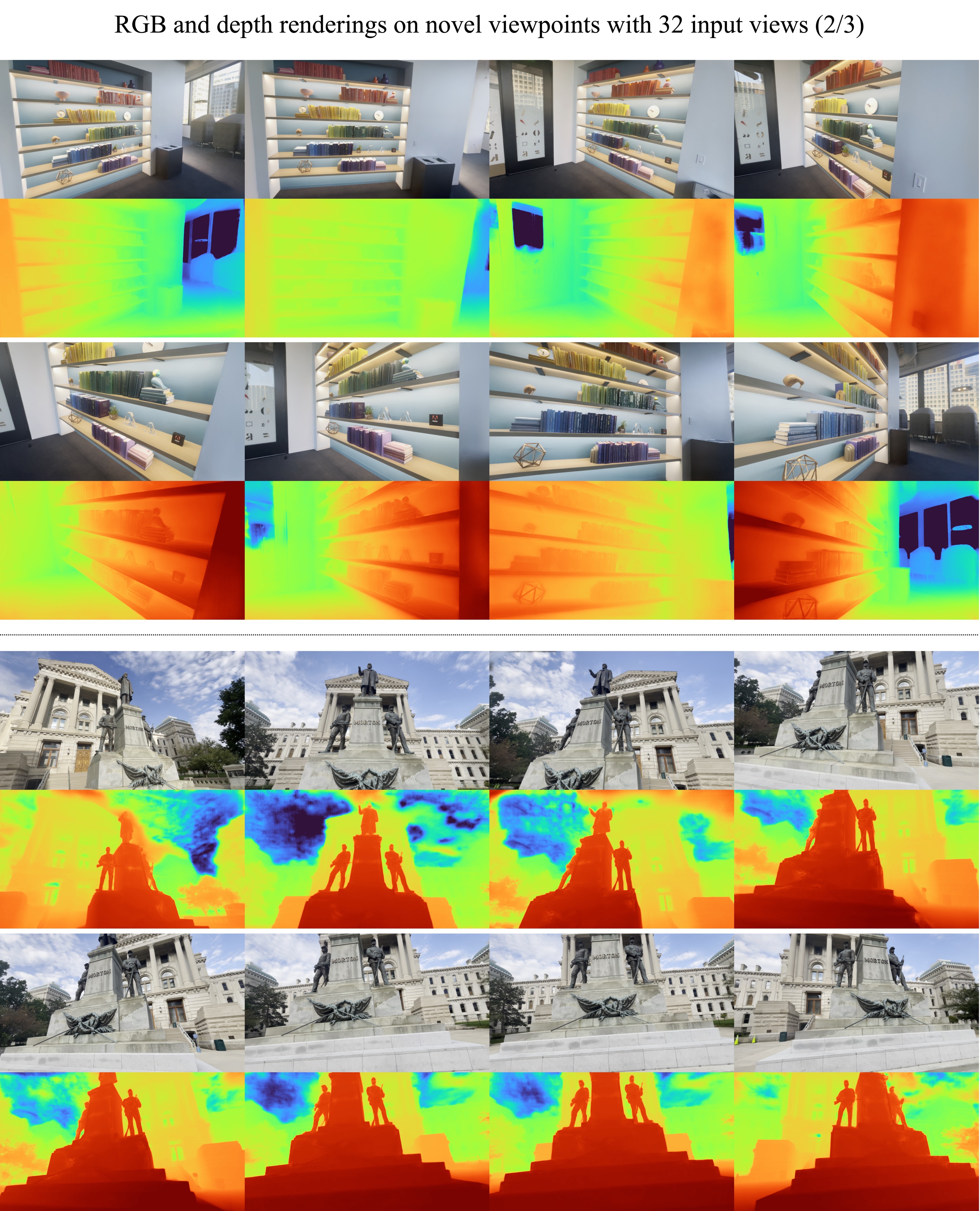}
    \caption{
        Additional qualitative results of RGB and depth renderings on novel viewpoints with 32 input views (2/3) from the DL3DV test set. 
    }
    \label{fig:suppl_depth_rendering_2of3}
    
\end{figure*}

\begin{figure*}[h]
    \centering
    \includegraphics[width=1.0\textwidth]{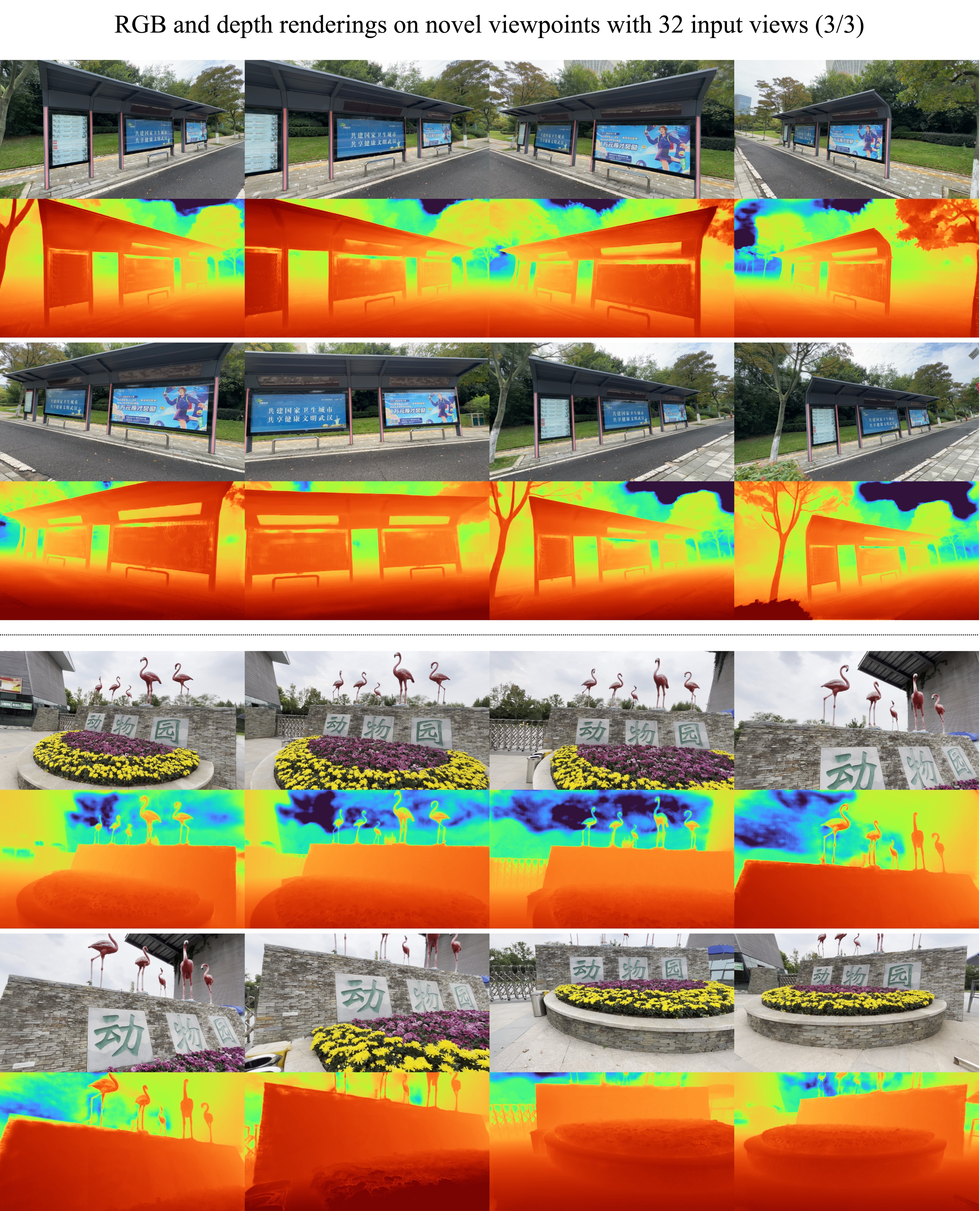}
    \caption{
        Additional qualitative results of RGB and depth renderings on novel viewpoints with 32 input views (3/3) from the DL3DV test set. 
    } 
    \label{fig:suppl_depth_rendering_3of3}
    
\end{figure*}

\begin{figure*}[h]
    \centering
    \includegraphics[width=1.0\textwidth]{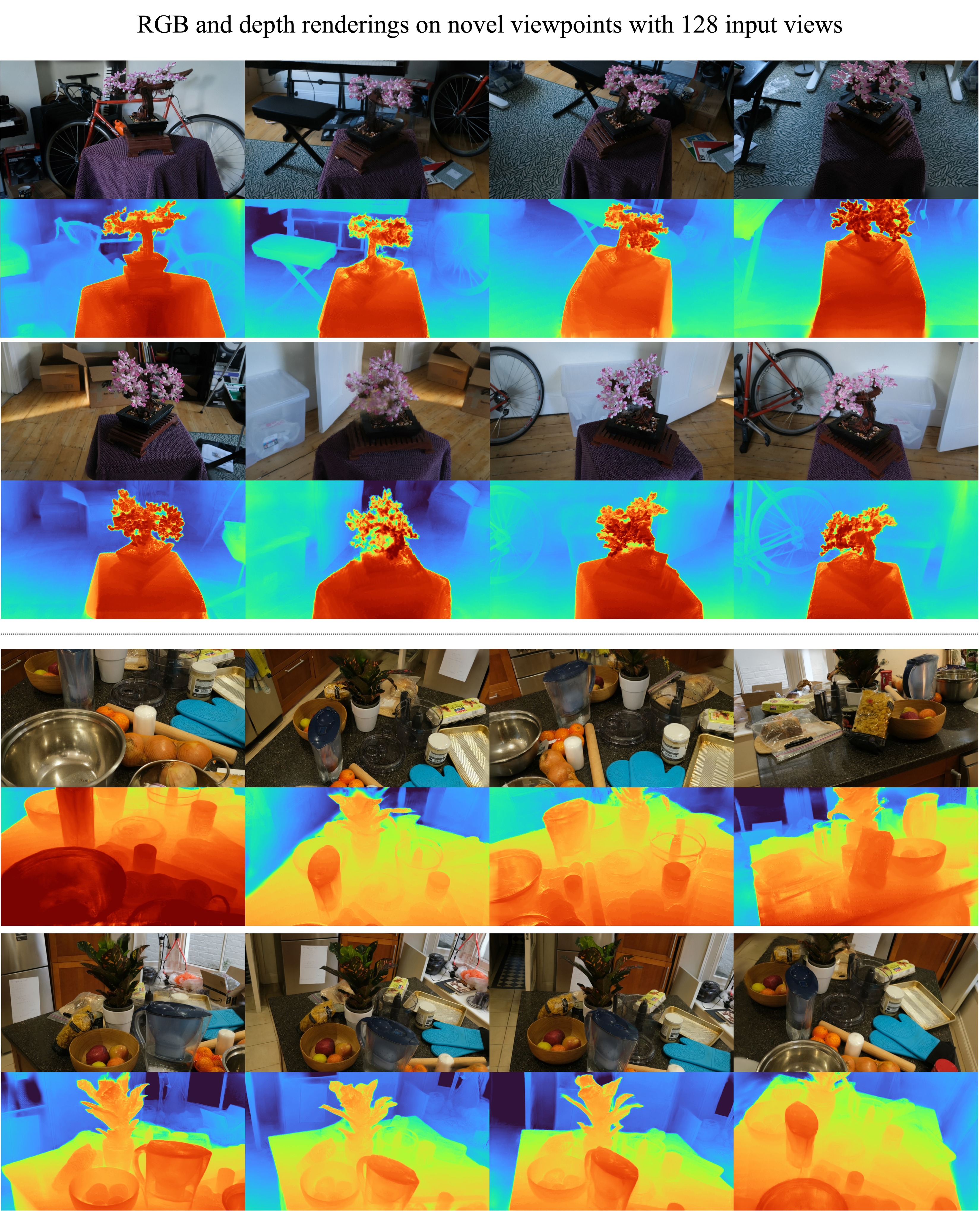}
    \caption{
        Additional qualitative results of RGB and depth renderings on novel viewpoints with 128 input views from the Mip-NeRF 360 dataset. 
    } 
    \label{fig:suppl_depth_rendering_zeroshot}
    
\end{figure*}

\begin{figure*}[h]
    \centering
    \includegraphics[width=1.0\textwidth]{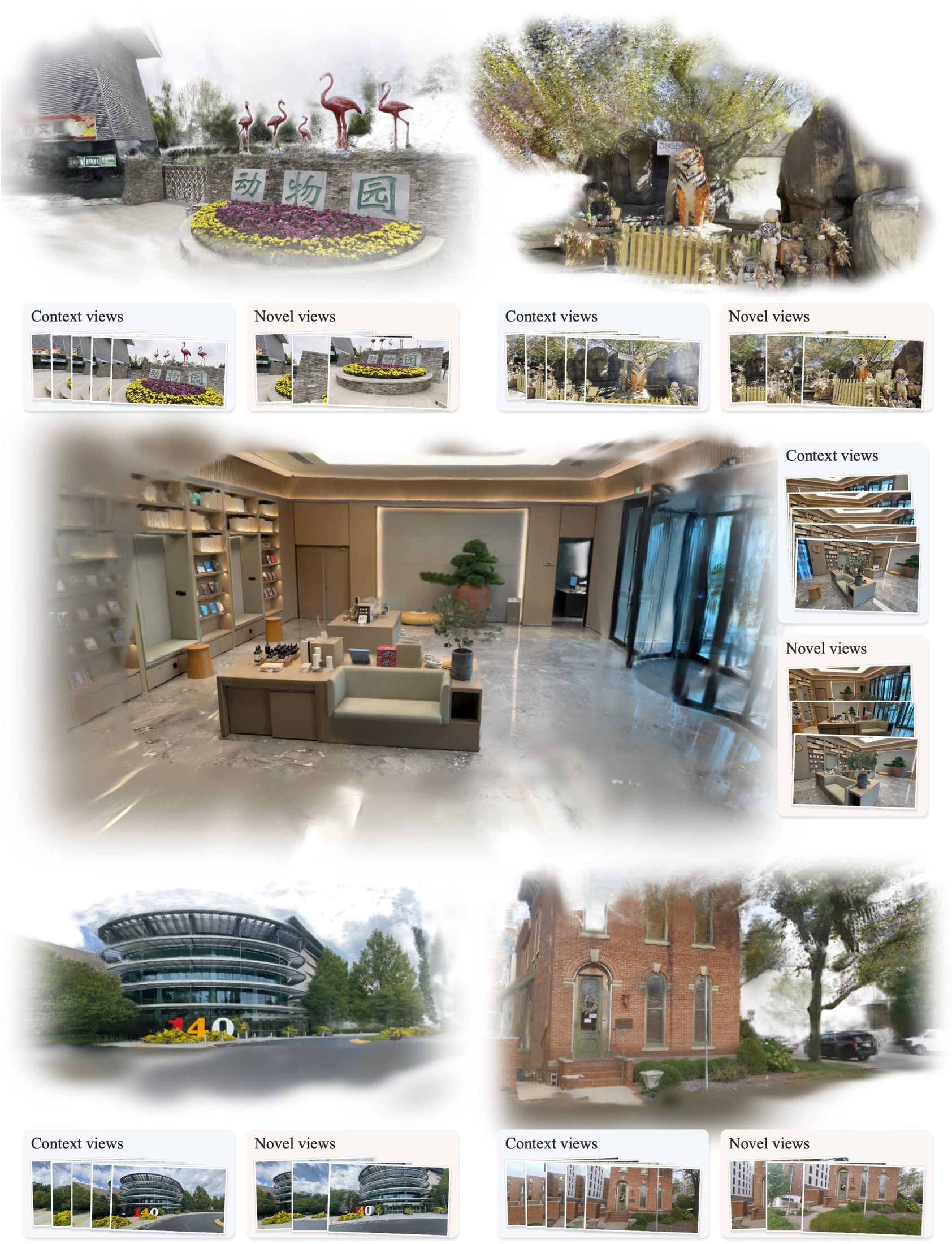}
    \caption{
        Additional novel-view renderings and reconstructed 3D Gaussians on DL3DV with 32 input views.
    } 
    \label{fig:suppl_gs_visualization}
    
\end{figure*}

We provide qualitative comparisons with prior baselines on the high-resolution DL3DV test set in \cref{fig:suppl_color_rendering}, and additional RGB and depth renderings at novel viewpoints with 32 input views on DL3DV (\cref{fig:suppl_depth_rendering_1of3,fig:suppl_depth_rendering_2of3,fig:suppl_depth_rendering_3of3}) and 128 input views on the unseen Mip-NeRF 360 scenes (\cref{fig:suppl_depth_rendering_zeroshot}). \cref{fig:suppl_gs_visualization} shows novel-view renderings and the reconstructed 3D Gaussians on DL3DV with 32 input views.

\vspace{-2mm}

\section{Limitations}
\label{sec:limitations}

\vspace{-2mm}

Our method relies on an input point cloud, obtained either from a Structure-from-Motion pipeline or from a geometry foundation model. While the framework tolerates moderate gaps, noise, and misalignment in this input, severely degraded geometry, such as when the upstream estimator fails on highly reflective or transparent surfaces, can still propagate to the reconstruction. In addition, performance gradually decreases when the number of input views substantially exceeds the training distribution, and adapting the model to such regimes would likely require further finetuning.

\end{document}